\documentclass{article}

\usepackage{PRIMEarxiv}

\usepackage{amsmath,amsthm}
\usepackage{amsfonts}
\usepackage{graphicx}
\usepackage{float}
\usepackage{siunitx}
\usepackage{subfigure}
\usepackage{booktabs}
\usepackage{algorithm}
\usepackage{algpseudocode}
\usepackage{listings}
\usepackage{appendix}
\usepackage{pdflscape}
\usepackage[sort]{cite}

\newtheorem{lemma}{Lemma}

\newtheorem{theorem}{Theorem}

\usepackage{hyperref}

\newcommand{\I}{\mathbf{I}}

\title{Solving the Inverse Problem for the Bloch–McConnell Equations in Quantitative CEST MRI}

\author{
  \parbox{\textwidth}{\centering
    \setlength{\tabcolsep}{0pt}%
    \begin{tabular*}{0.9\textwidth}{@{\extracolsep{\fill}}cccc}
      Chu Chen$^{1,\dagger}$ & Raymond H. Chan$^{2,3}$ & Graham Treece$^{1}$ & Kannie W. Y. Chan$^{3,4,5}$
    \end{tabular*}
    \\[4pt]
    \begin{tabular*}{0.6\textwidth}{@{\extracolsep{\fill}}cc}
      Carola-Bibiane Schönlieb$^{6}$ & Davide Murari$^{6}$
    \end{tabular*}
    \\[10pt]
    \normalfont\small
    $^{1}$Department of Engineering, University of Cambridge, Cambridge, UK \\
    $^{2}$School of Data Science and Department of Operations and Risk Management, Lingnan University, Hong Kong \\
    $^{3}$Hong Kong Centre for Cerebro-cardiovascular Health Engineering, Hong Kong \\
    $^{4}$Department of Biomedical Engineering, City University of Hong Kong, Hong Kong \\
    $^{5}$Russell H. Morgan Department of Radiology and Radiological Science, School of Medicine, Johns Hopkins University, Baltimore, MD, USA \\
    $^{6}$Department of Applied Mathematics and Theoretical Physics, University of Cambridge, Cambridge, UK \\[4pt]
    $^{\dagger}$Corresponding author: \texttt{cc2331@cam.ac.uk}
  }
}

\begin{document}
\maketitle

\begin{abstract}
Recovering spatially varying pool fractions and exchange rates from finitely sampled chemical exchange saturation transfer (CEST) Z-spectra is a nonlinear parameter-identification problem with coupled and repeatedly evaluated Bloch-McConnell (BM) dynamics. We formulate this problem using an implicit neural representation (INR) of the unknown parameter field and a differentiable BM forward map. The coordinate network provides a shared spatial parameterization, while spectral fidelity and frequency-derivative terms define the data discrepancy. For the stiff, radio-frequency-driven forward system, we compare different differentiable solvers, with Radau IIA providing the best overall performance among those considered. A contractivity analysis of the underlying dynamics validates the empirical evidence, explaining that the forward stability of the numerical solver is fundamental for an efficient reconstruction of the desired parameter fields. We numerically investigate both the forward discretization and the parameter-recovery inverse problems. Our proposed framework achieves prescribed accuracy on substantially coarser temporal grids than previously considered approaches across various forcing settings, establishing it as an efficient pathway for the inverse problem of BM quantification.
\end{abstract}


\section{Introduction}
Chemical exchange saturation transfer (CEST) magnetic resonance imaging (MRI) indirectly detects dilute-solute protons. A radio-frequency (RF) pulse train saturates a solute resonance, chemical exchange transfers the saturation to the abundant water pool, and the attenuated water signal, recorded as a function of the saturation frequency offset, forms the Z-spectrum \cite{ward2000new,zhou2003using,vinogradov2013cest,zaiss2013chemical}. CEST contrasts have been studied in brain tumors, stroke, and neurodegeneration \cite{zhou2011differentiation,cai2012magnetic,tietze2014assessment,chen2021early}. CEST-weighted contrasts mix exchange, direct water saturation, semisolid magnetization transfer, and relaxation, and depend on the saturation protocol \cite{zaiss2013chemical,kang2026physics}, hence quantitative CEST aims to seek the underlying exchange rates and pool fractions. The saturation process is described by the Bloch--McConnell (BM) equations \cite{mcconnell1958reaction}, which couple the Bloch equations of water and solute pools through chemical exchange. They have previously been used to model CEST with two pools \cite{zhou2004quantitative}, with multiple pools \cite{woessner2005numerical,li2008four,sun2010simplified}, and together with semisolid magnetization transfer \cite{zaiss2015combined}. For a given saturation protocol, the BM equations define a parameter-to-data map from exchange rates and pool fractions to the Z-spectrum.

Recovering the parameters is a nonlinear, ill-conditioned identification problem, since a finite number of offsets are observed and the solute pools are seen only through the water signal. Analytical quantification methods hold only in restricted saturation regimes and require dedicated acquisitions \cite{mcmahon2006quantifying,dixon2010concentration,zaiss2018quesp,stabinska2017quantitative}, whereas Lorentzian fits \cite{zaiss2011quantitative,chen2019creatine,chen2025high} recover line-shape parameters rather than exchange parameters. Fitting the full BM model, voxel by voxel or by dictionary matching, retains the physical interpretation at the price of many forward solves \cite{woessner2005numerical,cohen2018rapid}.

The forward operator of this inverse problem depends on the solution of the BM equations. What remains open is the role of the numerical solver used to approximate it and, more precisely, the properties it should satisfy for an efficient and reliable reconstruction process. A recent work \cite{finkelstein2025multi} develops a self-supervised pipeline that fits a differentiable BM simulator to the data of a single subject. Still, their analysis relies on a piecewise rectangular saturation, which simplifies the forward solve since such a system admits an exact piecewise-exponential solution. Comparisons of BM solvers measure forward accuracy against an exact solution for piecewise-constant fields \cite{graf2021accuracy}. For shaped pulses, numerical time discretization introduces an approximation error in the forward model that may significantly affect parameter reconstruction, even when the forward error is small \cite{kaipio2007statistical}. To the best of our knowledge, no prior work has examined how forward accuracy transfers to the recovered BM parameters, or which integrator should be adopted to design an efficient optimization loop.

We study this question with BM-INR, a reconstruction process based on a differentiable simulator applied to the BM equations with an implicit neural representation (INR) of the unknown parameter fields. Comparing different solvers and their properties both theoretically and empirically, we find that the third-order method Radau~IIA \cite[Chapter IV.5]{wanner1996solving} provides a valid compromise between efficiency and accuracy of the reconstruction process. Leveraging the assumed periodicity of the pulse, the one-step maps are composed into a pulse propagator \(G\), and a train of \(\beta\) identical pulses is evaluated as the matrix power \(G^\beta\), so that the training cost depends on the number \(n_{\mathrm{seg}}\) of substeps per pulse but not as much on \(\beta\). The unknown field of pool fractions and exchange rates is represented using an INR, which couples voxels via shared network weights and implicitly regularizes the field. The network is trained by minimizing a self-supervised loss based on the Z-spectra alone.

To understand which numerical integrators suit these forward dynamics, we analyze how one-step methods propagate errors in the forced BM system. We derive that the equations provide non-expansive dynamics with respect to a diagonally-weighted $\ell^2$ metric. This weighting can be explicitly computed from the exchange rates of the BM equations. This analysis isolates how the global approximation error is affected by the solver's stability and its local truncation error\cite{wanner1996solving}, supporting the need for B-stable numerical solvers such as Radau IIA. 

The numerical experiments separate the forward discretization error from the error in the recovered parameters on a synthetic four-pool benchmark generated by an independent simulator, across a range of pulse-train lengths and temporal resolutions. The two errors are related, but forward accuracy does not guarantee accurate parameter reconstruction, since a temporal grid determined solely by forward-solver accuracy can still be too coarse for identification within the desired tolerance. Choice of integrator is therefore a modeling decision of the inverse problem rather than an implementation detail, and by comparing different solvers, both in the forward and the inverse problems, we provide an unbiased comparison leading to the conclusion that Radau IIA is a good fit for this problem.

\paragraph{Main contributions.}
Our contributions are as follows:
\begin{itemize}
    \item \emph{An inverse framework for shaped pulse trains.} Unlike differentiable BM pipelines for piecewise-constant saturation and analytical methods for restricted regimes, BM-INR fits the full BM model under a pulse train directly to the Z-spectra, without steady-state assumptions or external training data. The periodic extension of the solution map makes the training cost largely independent of the number of pulses.
    \item \emph{An error analysis of the forced BM system.} We derive that the BM system is non-expansive with respect to a diagonally-weighted Euclidean metric. This property is numerically preserved unconditionally from the choice of the integration step-size by B-stable methods, whereas every explicit method needs a step-restriction affected by the stiffness of the forward dynamics.
    \item \emph{A comparison of integrators in the forward and inverse problems.} We evaluate each integrator separately on the forward map and inside BM-INR, and validate the Radau~IIA method as the one providing the best-balanced results among those considered.
\end{itemize}

Together, these advances provide an efficient and robust pathway for reconstructing spatial distributions of molecular concentrations and exchange rates from CEST MRI data, and establish INR‑based physics‑informed modeling as a promising direction for quantitative CEST imaging. Section~\ref{sec:relatedWork} reviews related work, Section~\ref{sec:methodology} formulates the inverse problem and the forward operator, Section~\ref{sec:theoreticalError} develops the error analysis, and Section~\ref{sec:numericalExperiments} reports the experiments and discusses their scope.

\section{Related Work}\label{sec:relatedWork}
\subsection{Model-based quantitative CEST}
Analytical methods relate the water signal in closed form to the exchange rate of a single solute pool. QUEST and QUESP vary the saturation time and power \cite{mcmahon2006quantifying} and were refined through the equivalence of spin-lock theory and CEST \cite{zaiss2018quesp}. Other closed-form constructions recover concentrations or exchange rates from the dependence of the steady-state signal on saturation power \cite{dixon2010concentration}, including pulsed saturation \cite{meissner2015quantitative} and clinical comparisons \cite{stabinska2017quantitative}. These relations rest on assumptions on the saturation regime, such as well-separated resonances, a steady state, or offsets larger than the RF amplitude, and they require several acquisitions with varied saturation power or duration. Lorentzian decompositions \cite{zaiss2011quantitative,yuwen2017direct,chen2019creatine,huemer2024improved,chen2025high} and relaxation-compensated metrics \cite{goerke2019relaxation} isolate individual contrasts from a single Z-spectrum, but their line-shape parameters are not the exchange rates and pool fractions of the BM model.

Full BM fitting avoids these approximations. Numerical BM solutions have been fitted to measured Z-spectra of a three-pool system \cite{woessner2005numerical}, and BM modeling has been extended to four pools, including macromolecular magnetization transfer \cite{li2008four} and approximated in a scalable form built from the two-pool model \cite{sun2010simplified}. CEST fingerprinting \cite{cohen2018rapid}, following magnetic resonance fingerprinting \cite{ma2013magnetic}, matches measured signal trajectories to a dictionary of BM simulations, which grows exponentially with the number of parameters \cite{finkelstein2025multi}. Networks trained on simulated or fitted data \cite{glang2020deepcest,hunger2023deepcest,singh2023bloch,rajput2023physics} accelerate inference but inherit the coverage and the model assumptions of their training data. ANNCEST \cite{chen2020vivo}, for example, trains a feed-forward network on three-pool BM simulations that include inhomogeneity and noise, and maps the Z-spectrum of each voxel to the parameters that generate the spectra, including phosphocreatine concentration and its exchange rate.

The ability to differentiate the BM model allows its use in reconstruction rather than simply generating training data. Finkelstein et al.\ \cite{finkelstein2025multi} place a differentiable BM simulator inside the learning loop, together with an MLP reconstructor that maps the per-voxel signals to the parameters, on the data of a single subject without a dictionary. For each rectangular spin-lock block, their simulator uses the matrix exponential to solve the constant-coefficient BM equations exactly and passes the final magnetization of that block to the next as its initial condition. For other pulse shapes, they use a matched-RMS approximation or a Magnus expansion. The work shows that a self-supervised, physics-based reconstruction of multiple CEST parameters is feasible from the data of one subject. Kang et al.\ \cite{kang2026physics} replace a non-differentiable Bloch model by a learned surrogate in order to optimize saturation-transfer MRF schedules, so that the schedule can be optimized through the surrogate at the price of an approximation error of the forward map. Our approach is also closely related to neural ordinary differential equations (neural ODEs) \cite{chen2018neural,kidger2022neural}, where a neural network parametrizes the vector field of a differential equation and is trained through a differentiable ODE solver. In our case, however, the vector field retains the prescribed BM structure, and the neural network parametrizes only the spatially varying physical parameters.

BM-INR is a full-model approach that fits the BM equations directly to the Z-spectra, without the regime assumptions of analytical methods, without a dictionary or simulated training data, and its forward map is a numerical integrator whose error is analyzed. Finkelstein et al.~\cite{finkelstein2025multi} share the self-supervised setting but leave two main aspects open. First, how accurately does the matrix exponential propagate magnetization under shaped pulses if the BM coefficients are held at their values at the start of each time step, and how does this approximation affect parameter recovery? In our Gaussian pulse-train experiments, this scheme exhibits first-order convergence in the forward test and the largest standard deviation of the mean reconstruction error across the tested pulse counts and time grids (Section~\ref{sec:aggregateComparison}). Second, their reconstructor maps the signals of each voxel to parameters independent of the voxel position, so the parameter field is not coupled spatially. BM-INR takes a spatial vector field as input, and the shared network acts as a spatial regularizer of the parameter field.

\subsection{Time integration of the Bloch--McConnell equations and discretization error}
Graf et al.\ \cite{graf2021accuracy} derived an exact solution of a BM time step with piecewise-constant fields and compared nine solution methods against it, including the matrix exponential, implicit Euler, Crank--Nicolson, and adaptive Runge--Kutta. The accuracy varied strongly, in particular for short relaxation times and long pulses. Pulseq-CEST \cite{herz2021pulseq} and CESTsimu \cite{zhang2025cestsimu} provide open-source BM simulation for exactly defined saturation periods. For exponential-based steps, computing the matrix exponential is itself delicate, and exponential integrators admit error bounds that do not depend on stiffness \cite{hochbruck2010exponential}. The stability theory of stiff linear systems is classical \cite{wanner1996solving,DekkerVerwer1984,HAIRER1996205,soderlind2024logarithmic,FB-CTDS}. In particular, the error-growth functions of \cite{HAIRER1996205} and the logarithmic-norm bounds of \cite{soderlind2024logarithmic} bound the propagation of local errors for linear systems that are dissipative in a suitable norm, independently of the stiffness.

The studies above evaluate BM solvers as forward simulators, mostly for piecewise-constant fields, and do not follow the discretization error into the recovered parameters. We use the classical stability theory to analyze how this error propagates in the stiff, forced BM system (Section~\ref{sec:theoreticalError}), and we quantify how it reaches the recovered parameters on data generated by an independent simulator, CESTsimu \cite{zhang2025cestsimu}, which avoids the inverse crime (Section~\ref{sec:numericalExperiments}).

\subsection{Implicit neural representations for imaging inverse problems}
Coordinate-based networks represent a signal as a continuous function of position \cite{mildenhall2021nerf,sitzmann2020implicit,Saragadam_2023_CVPR}. Three properties make them attractive for imaging inverse problems. First, their representation capacity can be controlled. Multilayer perceptrons fit low-frequency components first \cite{rahaman2019spectral}, while Fourier-feature encodings \cite{tancik2020fourier} and modified activations \cite{sitzmann2020implicit,Saragadam_2023_CVPR} extend the representable bandwidth to fine detail. Second, this spectral bias acts as an implicit regularizer. When a network is fitted to indirect measurements of a single object, it reproduces the coherent structure prior to noise, and the continuity of the representation couples neighboring points without an explicit penalty. Third, since the input is a coordinate rather than a pixel grid, the representation does not depend on the sampling pattern. It can be queried at any subset of points, at arbitrary resolution, and on irregular domains, and the cost of an optimization step scales with the number of queried points rather than with the image size. These properties encourage its integration into CEST imaging problems: INRs have been combined with an explicit sparse prior for accelerated acquisitions \cite{liu2024scan}, with subspace regression \cite{chen2024implicit}, and with a Lorentzian line-shape model for parameter mapping \cite{chen2025high}. In these works, the INR serves as a continuous spatial representation of CEST images or line-shape parameters.

In BM-INR, the INR represents the BM parameter field and is coupled to the full BM forward map rather than a line-shape model. The spectral bias and spatial coupling of the network serve as regularization for the ill-conditioned identification, and the coordinate input allows each optimization step to evaluate the forward map only at a random subset of pixels.

\section{Methodology}\label{sec:methodology}
Chemical exchange saturation transfer (CEST) experiments probe magnetization exchange between a bulk water pool and multiple solute pools. We consider a system of $N_{\mathrm{pool}}$ pools indexed by $r\in\{W\}\cup\mathcal{X}$, where $W$ denotes bulk water, $\mathcal{X}$ is the set of the $N_{\mathrm{pool}}-1$ solute pools, and $X\in\mathcal{X}$ denotes a generic solute pool. For each pool, the magnetization in the rotating frame is
$\mathbf{M}_r(t) = \begin{bmatrix} M_x^r(t)& M_y^r(t)& M_z^r(t)\end{bmatrix}^\top \in \mathbb{R}^3$,
and the full state vector is
\[
\mathbf{M}(t) = \begin{bmatrix}\mathbf{M}_W^\top(t)&(\mathbf{M}_X^\top(t))_{X\in\mathcal{X}}\end{bmatrix}^\top \in \mathbb{R}^{N_d},
\qquad N_d=3N_{\mathrm{pool}}.
\]
Let $R_1^r=1/T_1^r$ and $R_2^r=1/T_2^r$ denote longitudinal and transverse relaxation rates for pool $r$, $\omega_r$ its chemical shift, $\Delta\omega$ the saturation frequency offset, $\delta_r:=\Delta\omega-\omega_r$ the resulting off-resonance of pool $r$, and $\omega_1(t)$ the RF field amplitude in the rotating frame. Exchange rates are denoted by $k_{rr'}\ge 0$ for transfer from pool $r$ to pool $r'$. As is standard in CEST, each solute pool exchanges only with water, i.e., $k_{XX'}=0$ for $X,X'\in\mathcal{X}$, $X\neq X'$. The Bloch--McConnell (BM) equations for the pool $r$ can be written as
\begin{equation}\label{eq:bm_pool}
\frac{d\mathbf{M}_r}{dt}= \mathbf{S}_r(t)\mathbf{M}_r - \mathbf{R}_r\mathbf{M}_r - \sum_{r'\neq r} k_{rr'}\mathbf{M}_r + \sum_{r'\neq r} k_{r'r}\mathbf{M}_{r'} + \mathbf{C}_r,\quad \mathbf{M}_r(0)=\begin{bmatrix} 0 & 0 &M_0^r\end{bmatrix}^\top,
\end{equation}
where
\[
\mathbf{S}_r(t)=
\begin{bmatrix}
0 & -\delta_r & 0 \\
\delta_r & 0 & \omega_1(t) \\
0 & -\omega_1(t) & 0
\end{bmatrix},
\qquad \mathbf{R}_r=\mathrm{diag}(R_2^r, R_2^r, R_1^r),
\qquad \mathbf{C}_r=\begin{bmatrix} 0 & 0 & R_1^r M_0^r\end{bmatrix}^\top.
\]
Here $M_0^r$ is the equilibrium longitudinal magnetization of pool $r$, and $f_X:=M_0^X/M_0^W$ denotes the equilibrium fraction of solute pool $X$ relative to water. Stacking all pools yields the compact matrix form
\begin{equation}\label{eq:bm_global}
\frac{d\mathbf{M}}{dt}=\mathbf{A}_{\boldsymbol\zeta}(t;\boldsymbol\theta)\mathbf{M}(t)+\mathbf{C}_{\boldsymbol\zeta}(\boldsymbol\theta),
\qquad \mathbf{M}(0)=\mathbf{M}_0(\boldsymbol\theta),
\end{equation}
where $\boldsymbol\theta$ collects the unknown parameters to be estimated (specified in Section~\ref{sec:problemFormulation}) and the subscript $\boldsymbol\zeta=\{R_1^r,R_2^r,\omega_r\}_{r}$ collects the known pool constants. For a given offset $\Delta\omega$ and RF waveform $\omega_1(t)$, $\mathbf{A}_{\boldsymbol\zeta}(t;\boldsymbol\theta)$ collects RF rotation, relaxation, and exchange terms as in \eqref{eq:bm_pool}, $\mathbf{C}_{\boldsymbol\zeta}(\boldsymbol\theta)$ stacks the blocks $\mathbf{C}_r$, and the equilibrium state $\mathbf{M}_0(\boldsymbol\theta)$ stacks the blocks $\begin{bmatrix} 0&0 & M_0^r\end{bmatrix}^\top$. Since $\boldsymbol\zeta$ is fixed throughout, we omit the subscript below and write $\mathbf{A}(t;\boldsymbol\theta)$ and $\mathbf{C}(\boldsymbol\theta)$.

\subsection{Problem formulation}\label{sec:problemFormulation}
Let $\Omega\subset\mathbb{R}^2$ be the spatial domain, and let $\{\Delta\omega_m\}_{m=1}^K$ be the set of saturation frequency offsets used to acquire a CEST Z-spectrum. For a spatial location $\mathbf{p}\in\Omega$ and offset $\Delta\omega_m$, the BM system \eqref{eq:bm_global} is driven by the corresponding RF pulse train. The measured CEST signal is modeled as the water longitudinal magnetization at the fixed readout time $T$ and is normalized by the water equilibrium magnetization $M_0^W(\mathbf{p})$, i.e., 
\begin{equation}\label{eq:forward}
Z(\mathbf{p},\Delta\omega_m) = \mathcal{F}\big(\boldsymbol\theta(\mathbf{p});\Delta\omega_m\big)
:= \frac{M_z^W(T; \boldsymbol\theta(\mathbf{p}), \Delta\omega_m)}{M_0^W(\mathbf{p})}.
\end{equation}
We work in these normalized units throughout, i.e., $M_0^W=1$. The unknown parameter field $\boldsymbol\theta:\Omega\to\Theta$ consists of the solute fractions and solute-to-water exchange rates $\{f_X,k_{XW}\}_{X\in\mathcal{X}}$. The feasible set $\Theta$ encodes positivity, i.e., $f_X\ge 0$ and $k_{XW}\ge 0$, and any experiment-specific bounds.

Let $\mathcal{I}\subset\Omega$ denote the set of pixel locations in the region of interest (ROI). Given measurements $Z(\mathbf{p},\Delta\omega_m)$ for $\mathbf{p}\in\mathcal{I}$ and $m=1,\dots,K$, the inverse problem is to recover $\boldsymbol\theta(\mathbf{p})$ such that the BM model explains the data. The data-discrepancy term used in the computations is
\begin{equation}\label{eq:inverse_problem}
\min_{\boldsymbol\theta:\Omega\to\Theta}\;
\frac{1}{|\mathcal{I}|\,K}\sum_{\mathbf{p}\in\mathcal{I}}\sum_{m=1}^K
\left|\mathcal{F}\big(\boldsymbol\theta(\mathbf{p});\Delta\omega_m\big)-Z(\mathbf{p},\Delta\omega_m)\right|.
\end{equation}
This problem is ill-conditioned due to limited offsets and parameter coupling, motivating the regularized parameterization developed below. Moreover, \(\mathcal{F}\) is available only through a numerical solution of \eqref{eq:bm_global}, which is stiff but contractive in a weighted norm fixed by detailed balance. These two properties determine which time integrators yield an accurate and stable discrete forward operator (Sections~\ref{sec:forwardOperator} and~\ref{sec:theoreticalError}).

\subsection{Four-pool parameterization}\label{sec:blochMcConnell}
In the numerical experiments, we specialize to a four-pool system \(\{W,B,C,D\}\), corresponding to bulk water and three exchanging solute pools (amide, rNOE, and MT). Relaxation times \((T_1^r,T_2^r)\) and chemical shifts \(\omega_r\) (in ppm) are treated as known constants, with \(\omega_B=3.5\), \(\omega_C=-3.5\), and \(\omega_D=-2.5\)~ppm.
The spatially varying unknowns recovered by BM-INR are
\begin{equation}\label{eq:theta_six}
\boldsymbol\theta(\mathbf{p})
=
\big(
f_B(\mathbf{p}),\,k_{BW}(\mathbf{p}),\,
f_C(\mathbf{p}),\,k_{CW}(\mathbf{p}),\,
f_D(\mathbf{p}),\,k_{DW}(\mathbf{p})
\big)^\top,
\end{equation}
where \(f_X>0\) denotes the equilibrium pool fraction of solute pool \(X\) relative to water and \(k_{XW}\ge 0\) is the solute-to-water exchange rate.
Detailed balance supplies the reverse rates
\begin{equation}\label{eq:detailed_balance}
k_{WX}=f_X\,k_{XW},\qquad X\in\{B,C,D\}.
\end{equation}
The initial magnetization is taken at thermal equilibrium in the rotating frame,
\[
M_z^W(0)=1,\qquad
M_z^X(0)=f_X,\qquad
M_x^r(0)=M_y^r(0)=0,
\]
and the observed Z-spectrum sample at offset \(\Delta\omega_m\) is the water longitudinal magnetization after the saturation train (including RF-off delay), as in \eqref{eq:forward}.

\begin{figure}[t]
\centering
\includegraphics[width=\textwidth]{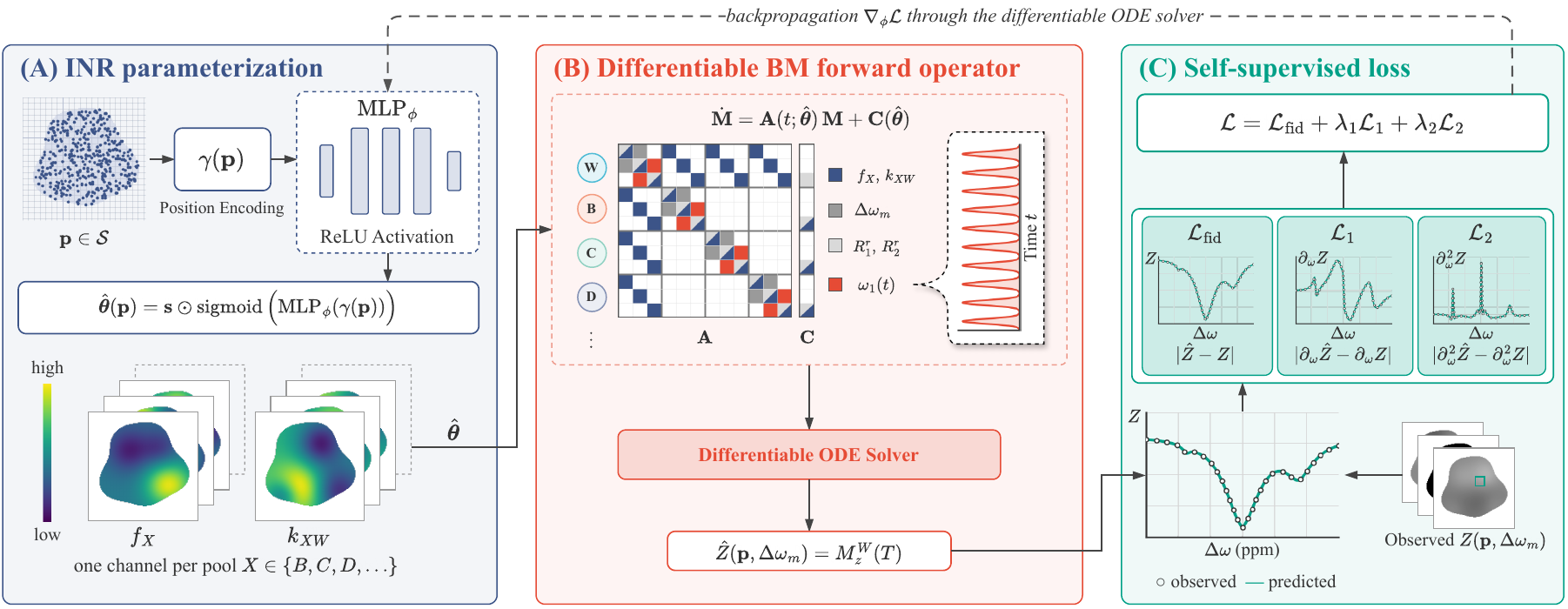}
\caption{Overview of BM-INR. (A) An INR maps from vector field \(\mathbf p\) to continuous parameter fields \(\hat{\boldsymbol\theta}=(f_X,k_{XW})\). (B) \(\hat{\boldsymbol\theta}\) assembles the Bloch--McConnell system \(\mathbf A(t;\hat{\boldsymbol\theta})\), \(\mathbf C(\hat{\boldsymbol\theta})\) (entries colored by their dependence), which then maps to \(\hat Z(\mathbf p,\Delta\omega_k)\) by a differentiable ODE solver with a fast propagator. (C) The prediction is compared with the observed Z-spectra through a fidelity term and first- and second-order spectral-difference terms, and \(\nabla_\phi\mathcal L\) is back-propagated through the differentiable operator to the network (dashed path).}
\label{fig:bminr_framework}
\end{figure}

\subsection{INR parameterization of the parameter field}\label{sec:inrParameterization}
Figure~\ref{fig:bminr_framework} gives an overview of the resulting BM-INR pipeline, whose three components are detailed below. Pixel-wise estimation of \(\boldsymbol\theta(\mathbf{p})\) is expensive, as every pixel needs its own nonlinear fit, and it ignores spatial correlations. Instead, we represent the unknowns by a vector field-based network \(\Phi_\phi:\mathbb{R}^2\to\mathbb{R}^6\), \(\hat{\boldsymbol\theta}(\mathbf{p})=\Phi_\phi(\mathbf{p})\). Pixel locations are written in normalized image coordinates \(\mathbf{p}=(p_1,p_2)\in[-1,1]^2\), and each coordinate \(u\in[-1,1]\) is mapped by a positional encoding \cite{mildenhall2021nerf} with \(N_{\mathrm{freq}}\) frequencies,
\begin{equation}\label{eq:posenc}
\gamma(u)=\big(u,\;\sin(2^0\pi u),\;\cos(2^0\pi u),\;\dots,\;\sin(2^{N_{\mathrm{freq}}-1}\pi u),\;\cos(2^{N_{\mathrm{freq}}-1}\pi u)\big), \qquad \gamma(\mathbf{p})=\big(\gamma(p_1),\gamma(p_2)\big).
\end{equation}
The network predicts
\begin{equation}\label{eq:inr}
\hat{\boldsymbol\theta}(\mathbf{p})=\mathbf{s}\odot\operatorname{sigmoid}\!\big(\mathrm{MLP}_\phi(\gamma(\mathbf{p}))\big),
\end{equation}
where \(\operatorname{sigmoid}\) is the logistic function applied entrywise, \(\odot\) is the Hadamard product, and the vector \(\mathbf{s}=(s_f,s_k,s_f,s_k,s_f,s_k)^\top\) scales the six channels to the physical ranges used in training (we take \(s_f=0.2\) and \(s_k=60\,\mathrm{s}^{-1}\)). This ensures that all the parameters are non-negative and are upper-bounded by a suitable scalar. In all reported experiments, \(\mathrm{MLP}_\phi\) is a ReLU multilayer perceptron with three hidden layers of width \(1024\) and a multi-output layer. Representing the parameter maps by a shared coordinate network couples spatial locations through common network weights and introduces an implicit spatial regularization of the recovered parameter field.

\subsection{Differentiable forward operator}
\label{sec:forwardOperator}
For a fixed offset and spatial location, write the inhomogeneous BM dynamics as
\begin{equation}\label{eq:bm_affine}
\dot{\mathbf{M}}(t)=\mathbf{A}(t)\mathbf{M}(t)+\mathbf{C},
\end{equation}
with \(\mathbf{M}(t)\in\mathbb{R}^{N_d}\) (\(N_d=12\) for the four-pool model). Let \(n_{\mathrm{seg}}\) be the number of substeps per saturation pulse and let \(\beta\) be the number of identical pulses in the train. With total saturation duration \(T_{\mathrm{sat}}\), the pulse length \(t_{\mathrm{p}}\) and the substep length \(h\) are
\begin{equation}\label{eq:nseg_dt}
t_{\mathrm{p}}=\frac{T_{\mathrm{sat}}}{\beta},\qquad
h=\frac{t_{\mathrm{p}}}{n_{\mathrm{seg}}}.
\end{equation}
A one-step method advances the state from \(t_n\) to \(t_{n+1}=t_n+h\) by \(\mathbf{M}_{n+1}=\Psi_{h,n}(\mathbf{M}_n)\), where \(\Psi_{h,n}\) is the one-step map analyzed in Section~\ref{sec:theoreticalError}. Because \eqref{eq:bm_affine} is affine in \(\mathbf{M}\), every Runge--Kutta method whose stage equations are uniquely solvable, and every exponential integrator with frozen coefficients, yields an affine one-step map
\begin{equation}\label{eq:affine_step}
\mathbf{M}_{n+1}=\mathbf{E}_n\mathbf{M}_n+\mathbf{F}_n,
\qquad \mathbf{E}_n\in\mathbb{R}^{N_d\times N_d},\; \mathbf{F}_n\in\mathbb{R}^{N_d}.
\end{equation}
The matrices \(\mathbf{E}_n\) and \(\mathbf{F}_n\) depend on the parameters \(\boldsymbol\theta\), the step size \(h\), and the RF samples \(\omega_1\) within the substep, but not on the magnetization, and they are differentiable in \(\boldsymbol\theta\). These two properties are all that the forward operator below requires. The integrator enters only through \(\mathbf{E}_n\) and \(\mathbf{F}_n\), so BM-INR is not tied to a particular scheme. In this work we consider explicit Euler, the classical fourth-order Runge--Kutta method (RK4), implicit Euler, implicit midpoint, the exponential step with frozen coefficients, and the two-stage Radau~IIA method. For RK4, \(\mathbf{E}_n\) and \(\mathbf{F}_n\) are polynomials in \(h\) whose coefficients are products of \(\mathbf{A}(t_n)\), \(\mathbf{A}(t_n+h/2)\), \(\mathbf{A}(t_{n+1})\) and \(\mathbf{C}\). We provide a more detailed description of Radau~IIA in Section \ref{sec:radau}. The remaining choices give
\begin{equation}\label{eq:EF_examples}
\begin{array}{l|l|l}
\text{method} & \mathbf{E}_n & \mathbf{F}_n\\
\hline
\text{explicit Euler} & I+h\mathbf{A}(t_n) & h\mathbf{C}\\[1mm]
\text{implicit Euler} & \big(I-h\mathbf{A}(t_{n+1})\big)^{-1} & h\mathbf{E}_n\mathbf{C}\\[1mm]
\text{implicit midpoint} & \big(I-\tfrac h2\bar{\mathbf{A}}_n\big)^{-1}\big(I+\tfrac h2\bar{\mathbf{A}}_n\big) & h\big(I-\tfrac h2\bar{\mathbf{A}}_n\big)^{-1}\mathbf{C}\\[1mm]
\text{exponential (frozen coefficients)} & e^{h\mathbf{A}(t_n)} & (I-\mathbf{E}_n)\,\mathbf{M}_{\mathrm{ss},n}
\end{array}
\end{equation}
with \(\bar{\mathbf{A}}_n=\mathbf{A}(t_n+h/2)\). Assuming that $\mathbf A(t_n)$ is invertible, as guaranteed by the dissipativity properties established in Section~\ref{sec:theoreticalError}, we define $\mathbf M_{\mathrm{ss},n}=-\mathbf A(t_n)^{-1}\mathbf C$. The exponential step is exact when $\mathbf A(t)$ is constant over the substep. For shaped RF pulses, it instead approximates $\mathbf A(t)$ by freezing $\omega_1(t)$ at the beginning of each substep.

\paragraph{Affine matrix propagator.}
The substep map \eqref{eq:affine_step} is the only place where the continuous dynamics \eqref{eq:bm_affine} are approximated. It fixes how one step acts, whichever integrator is used. The propagator described next fixes how these substep maps are chained over a pulse and over the train. It works on the substep maps themselves rather than on a particular magnetization vector, and it introduces no further approximation. Lifting to homogeneous coordinates
\(\mathbf{M}^{\mathrm{aug}}=(\mathbf{M}^\top,1)^\top\in\mathbb{R}^{N_d+1}\), the substep map \eqref{eq:affine_step}
becomes the linear \((N_d+1)\times(N_d+1)\) propagator
\begin{equation}\label{eq:substep_prop}
G_n=\begin{pmatrix}\mathbf{E}_n & \mathbf{F}_n\\ \mathbf{0}^\top & 1\end{pmatrix},
\qquad
\mathbf{M}_{n+1}^{\mathrm{aug}}=G_n\,\mathbf{M}_n^{\mathrm{aug}}.
\end{equation}
Within a pulse, substep \(n=0,\dots,n_{\mathrm{seg}}-1\) samples \(\omega_1\) at the nodes of the method in \([t_n,t_{n+1}]\), with \(t_n=nh\) measured from the start of the pulse, so the substep propagators \(G_n\) differ from one another. Across pulses, however, they repeat exactly, because every pulse has the same waveform. Composing the substep maps of one pulse in temporal order gives the one-pulse propagator
\begin{equation}\label{eq:pulse_prop}
G=G_{n_{\mathrm{seg}}-1}\cdots G_{1}G_{0},
\end{equation}
and the full train is obtained by matrix powering,
\begin{equation}\label{eq:train_prop}
\mathbf{M}_{\mathrm{end}}^{\mathrm{aug}}=G^{\beta}\,\mathbf{M}_0^{\mathrm{aug}},
\end{equation}
where \(\mathbf{M}_0=\mathbf{M}_0(\boldsymbol\theta)\) is the equilibrium state of \eqref{eq:bm_global}, i.e., \(\mathbf{M}_0=(0,0,1,\;0,0,f_B,\;0,0,f_C,\;0,0,f_D)^\top\) for the four-pool model. Since composing affine maps is exact, \(G^{k}\mathbf{M}_0^{\mathrm{aug}}\) coincides (up to rounding) with the state obtained by applying \eqref{eq:affine_step} sequentially over \(k\,n_{\mathrm{seg}}\) substeps, for every \(k\le\beta\). The propagator therefore changes the cost of the forward model but not its accuracy, and the discretization error of the forward map is exactly that of the chosen one-step method, analyzed in Section~\ref{sec:theoreticalError}. The cost changes as follows. Sequential stepping evaluates \(\beta\,n_{\mathrm{seg}}\) substep maps, which for an implicit method means \(\beta\,n_{\mathrm{seg}}\) linear solves. The propagator requires only the \(n_{\mathrm{seg}}\) substep maps of one pulse and \(n_{\mathrm{seg}}\) products of \((N_d+1)\times(N_d+1)\) matrices, plus \(\mathcal{O}(\log_2\beta)\) products to form \(G^\beta\). Its cost is therefore essentially independent of the number of pulses. Each pixel--offset pair has its own \(\mathbf{A}\), and hence its own \(G\). All pairs of a mini-batch are processed as one batch of small dense matrices. Although this construction is independent of the underlying integrator, B-stable methods as Radau IIA are particularly suitable for repeated-pulse propagation, as they preserve the nonexpansiveness of the BM dynamics in a suitable weighted norm, as discussed in Section~\ref{sec:theoreticalError}.

\paragraph{RF-off intervals, readout and differentiability.}
During any RF-off interval, \(\omega_1=0\) and the generator \(\mathbf{A}_{\mathrm{off}}\) is time invariant, so an interval of length \(t_{\mathrm{off}}\) is evaluated exactly by the matrix exponential. In the homogeneous coordinates of \eqref{eq:substep_prop}, it is the propagator
\begin{equation}\label{eq:post_delay}
G_{\mathrm{off}}(t_{\mathrm{off}})=\begin{pmatrix}e^{\mathbf{A}_{\mathrm{off}}t_{\mathrm{off}}} & \big(I-e^{\mathbf{A}_{\mathrm{off}}t_{\mathrm{off}}}\big)\mathbf{M}_{\mathrm{ss}}\\ \mathbf{0}^\top & 1\end{pmatrix},
\qquad
\mathbf{M}_{\mathrm{ss}}=-\mathbf{A}_{\mathrm{off}}^{-1}\mathbf{C},
\end{equation}
i.e., \(\mathbf{M}(t+t_{\mathrm{off}})=e^{\mathbf{A}_{\mathrm{off}}t_{\mathrm{off}}}(\mathbf{M}(t)-\mathbf{M}_{\mathrm{ss}})+\mathbf{M}_{\mathrm{ss}}\). Pulse trains with an inter-pulse gap \(t_g\) are therefore handled without approximation by inserting \(G_{\mathrm{off}}(t_g)\) between consecutive pulses in \eqref{eq:train_prop},
\(\mathbf{M}_{\mathrm{end}}^{\mathrm{aug}}=G\,\big(G_{\mathrm{off}}(t_g)\,G\big)^{\beta-1}\mathbf{M}_0^{\mathrm{aug}}\), which is still formed by repeated powering. The predicted Z-spectrum sample is the water longitudinal component \(\hat Z=M_z^W(T)\). The resulting discrete forward map is denoted \(\mathcal{F}_{n_{\mathrm{seg}}}\). The parameters $\boldsymbol\theta$ enter through $\mathbf A$ (exchange rates and pool fractions) and through $\mathbf C$ and $\mathbf M_0$ (pool fractions). Every operation involved in the construction (linear solves, matrix products, matrix powers and matrix exponentials) is differentiable with respect to the model parameters. Thus, \(\nabla_\phi\mathcal{L}\) is obtained by reverse-mode automatic differentiation through the chain.

Section~\ref{sec:numericalExperiments} compares these integrators on the forward map and inside the inverse problem. Among them, the two-stage Radau~IIA method gives the best compromise between accuracy, robustness across pulse trains, and cost, and we use it by default. Given its privileged role in our experiments, we provide more details on it below. Section~\ref{sec:theoreticalError} also studies it theoretically, together with the lower-order schemes. This choice is empirical and specific to the tested set. Any other integrator with an affine step, for instance a Radau~IIA method with more stages or another higher-order implicit Runge--Kutta method, can be inserted into the same framework without further changes, at a higher cost per substep.

\subsubsection{Radau~IIA solver}\label{sec:radau}
The two-stage Radau~IIA method~\cite{wanner1996solving} evaluates the system matrix at the nodes \(t_n+h/3\) and \(t_{n+1}\), \(\mathbf{A}_{n,1}=\mathbf{A}(t_n+h/3)\) and \(\mathbf{A}_{n,2}=\mathbf{A}(t_{n+1})\), and determines the stage values \(\mathbf{Y}_1,\mathbf{Y}_2\) from
\begin{equation}\label{eq:radau_stages}
\begin{aligned}
\mathbf{Y}_1
&=
\mathbf{M}_n+h\Big(\tfrac{5}{12}(\mathbf{A}_{n,1}\mathbf{Y}_1+\mathbf{C})-\tfrac{1}{12}(\mathbf{A}_{n,2}\mathbf{Y}_2+\mathbf{C})\Big),\\
\mathbf{Y}_2
&=
\mathbf{M}_n+h\Big(\tfrac{3}{4}(\mathbf{A}_{n,1}\mathbf{Y}_1+\mathbf{C})+\tfrac{1}{4}(\mathbf{A}_{n,2}\mathbf{Y}_2+\mathbf{C})\Big).
\end{aligned}
\end{equation}
The method is stiffly accurate, so \(\mathbf{M}_{n+1}=\mathbf{Y}_2\). The stage equations are linear in \((\mathbf{Y}_1,\mathbf{Y}_2)\) with a right-hand side affine in \(\mathbf{M}_n\), and the matrices $\mathbf{E}_n$ and $\mathbf{F}_n$ of \eqref{eq:affine_step} are read off from the second block row of their solution map. More precisely,
\begin{equation}\label{eq:radau_EF}
\begin{pmatrix}\ast & \ast\\ \mathbf{E}_n & \mathbf{F}_n\end{pmatrix}
=
\begin{pmatrix}
I-\tfrac{5}{12}h\,\mathbf{A}_{n,1} & \tfrac{1}{12}h\,\mathbf{A}_{n,2}\\[2pt]
-\tfrac{3}{4}h\,\mathbf{A}_{n,1} & I-\tfrac{1}{4}h\,\mathbf{A}_{n,2}
\end{pmatrix}^{-1}
\begin{pmatrix} I & \tfrac{h}{3}\mathbf{C}\\[2pt] I & h\,\mathbf{C}\end{pmatrix}.
\end{equation}
The coefficients are thus obtained by solving a $2N_d\times 2N_d$ linear system with $N_d+1$ right-hand sides per substep.

\subsection{Self-supervised loss and training}
Let \(\hat Z(\mathbf{p},\Delta\omega_m)=\mathcal{F}_{n_{\mathrm{seg}}}(\hat{\boldsymbol\theta}(\mathbf{p});\Delta\omega_m)\) denote the predicted Z-spectrum and \(Z(\mathbf{p},\Delta\omega_m)\) the observed spectrum.
Training minimizes
\begin{equation}\label{eq:loss}
\mathcal{L}(\phi)=\mathcal{L}_{\mathrm{fid}}(\phi)+\lambda_1\,\mathcal{L}_{1}(\phi)+\lambda_2\,\mathcal{L}_{2}(\phi)
\end{equation}
over network parameters \(\phi\). The fidelity term is the masked \(\ell_1\)
mismatch averaged over pixels and offsets,
\begin{equation}\label{eq:fid}
\mathcal{L}_{\mathrm{fid}}=\frac{1}{|\mathcal{S}|\,K}\sum_{\mathbf{p}\in\mathcal{S}}\sum_{m=1}^{K}\big|\hat Z(\mathbf{p},\Delta\omega_m)-Z(\mathbf{p},\Delta\omega_m)\big|,
\end{equation}
where \(\mathcal{S}\subset\mathcal{I}\) is a random spatial mini-batch of the ROI (sampling rate \(5\%\) in our experiments). The spectral derivative penalties compare centered first and second differences along the offset axis. At a pixel \(\mathbf{p}\), writing \(Z_m=Z(\mathbf{p},\Delta\omega_m)\),
\begin{equation}\label{eq:d1d2}
\begin{aligned}
(\partial_\omega Z)_m
&=
\frac{Z_{m+1}-Z_{m-1}}{\Delta\omega_{m+1}-\Delta\omega_{m-1}},\\
(\partial_\omega^2 Z)_m
&=
\frac{Z_{m+1}-2Z_m+Z_{m-1}}
{\big((\Delta\omega_{m+1}-\Delta\omega_{m-1})/2\big)^2},
\end{aligned}
\end{equation}
evaluated at the interior offsets \(m=2,\dots,K-1\) and defined analogously for \(\hat Z\), and
\begin{equation}\label{eq:Ldi}
\mathcal{L}_{i}
=
\frac{1}{|\mathcal{S}|\,(K-2)}
\sum_{\mathbf{p}\in\mathcal{S}}\sum_{m=2}^{K-1}
\big|(\partial_\omega^i\hat Z)_m(\mathbf{p})-(\partial_\omega^i Z)_m(\mathbf{p})\big|,
\qquad i=1,2.
\end{equation}
We use \(\lambda_1=\lambda_2=5\), and the network weights are updated by Adam with a learning rate of \(10^{-4}\) for \(20\) epochs.
Algorithm~\ref{alg:bminr} summarizes the procedure, and Figure~\ref{fig:bminr_framework} illustrates one training iteration.

\begin{algorithm}[t]
\caption{BM-INR training with Radau~IIA forward model}
\label{alg:bminr}
\begin{algorithmic}[1]
\Require Observed Z-spectra \(\{Z(\mathbf{p},\Delta\omega_m)\}\), ROI \(\mathcal{I}\), \(n_{\mathrm{seg}}\), number of epochs \(N_{\mathrm{ep}}\)
\State Initialize INR parameters \(\phi\)
\For{each of the \(N_{\mathrm{ep}}\) epochs}
  \State Randomly partition \(\mathcal{I}\) into non-overlapping \(5\%\) batches
  \For{each batch \(\mathcal{S}\)}
    \State Predict \(\hat{\boldsymbol\theta}(\mathbf{p})\leftarrow\Phi_\phi(\mathbf{p})\) for \(\mathbf{p}\in\mathcal{S}\)
    \State Simulate \(\hat Z\leftarrow\mathcal{F}_{n_{\mathrm{seg}}}(\hat{\boldsymbol\theta})\) by \eqref{eq:radau_EF}--\eqref{eq:post_delay}
    \State Compute \(\mathcal{L}(\phi)\) from \eqref{eq:loss}--\eqref{eq:Ldi} on \(\mathcal{S}\)
    \State Update \(\phi\leftarrow\mathrm{Adam}(\phi,\nabla_\phi\mathcal{L})\)
  \EndFor
\EndFor
\State \Return parameter maps \(\hat{\boldsymbol\theta}=\Phi_\phi\) on \(\mathcal{I}\)
\end{algorithmic}
\end{algorithm}

\section{Theoretical error analysis}\label{sec:theoreticalError}

This section studies the stability and discretization error of the numerical methods used to construct the differentiable forward operator. We first establish weighted contractivity of the Bloch–McConnell dynamics and investigate how this property is inherited by suitable numerical integrators. We then analyze the propagation of local discretization errors and compare the stability properties of the methods considered in this paper. Finally, we derive explicit error bounds for implicit Euler, illustrating how the physical parameters and RF waveform influence the accuracy of the numerical solution.

\subsection{Weighted contractivity and error propagation}
We consider the inhomogeneous BM dynamics in \eqref{eq:bm_affine} defined on \(\mathbb{R}^{N_d}\). We focus on the four-pool model, for which $N_d=12$. The structural analysis extends to an arbitrary number of solute pools exchanging only with water. We decompose the system matrix as $\mathbf{A}(t)=\mathbf{S}(t)+\mathbf{H}$, where $\mathbf{H}\in\mathbb{R}^{N_d\times N_d}$ is constant. In pool-major ordering, these matrices take the form
\begin{align}
    \mathbf S(t)&=\operatorname{BlockDiag}\bigl(\mathbf S_W(t),\mathbf S_B(t),\mathbf S_C(t),\mathbf S_D(t)\bigr),\\
    \mathbf H
    &=
    \mathbf K\otimes \I_3
    -
    \operatorname{BlockDiag}(\mathbf R_W,\mathbf R_B,\mathbf R_C,\mathbf R_D),\label{eq:BMmatrixMcompact}
\end{align}
where $\otimes$ denotes the Kronecker product and the exchange matrix $\mathbf K$ is given by
\[
\mathbf K=
\begin{bmatrix}
-(k_{WB}+k_{WC}+k_{WD}) & k_{BW} & k_{CW} & k_{DW}\\
 k_{WB} & -k_{BW} & 0 & 0\\
 k_{WC} & 0 & -k_{CW} & 0\\
 k_{WD} & 0 & 0 & -k_{DW}
\end{bmatrix}.
\]
Throughout the analysis, we assume strictly positive relaxation rates and equilibrium pool fractions, and non-negative exchange rates satisfying the detailed-balance condition \eqref{eq:detailed_balance}.

We denote with
\[
    \mu_2(\mathbf U)
    :=
    \lambda_{\max}\!\left(\frac{\mathbf U+\mathbf U^\top}{2}\right)
\]
the Euclidean logarithmic norm of a matrix $\mathbf U\in\mathbb{R}^{N_d\times N_d}$; see \cite{FB-CTDS,soderlind2024logarithmic}.
\begin{lemma}[Bloch--McConnell structural constants]\label{lemma:BMdiagonalScaling}
Define the symmetric positive definite matrix
\begin{equation}\label{eq:BMscalingD}
    \mathbf D
    :=
    \operatorname{BlockDiag}\left(
    \I_3,
    f_B^{-1}\I_3,
    f_C^{-1}\I_3,
    f_D^{-1}\I_3
    \right).
\end{equation}
The matrix $\mathbf D$ has condition number
\begin{equation}\label{eq:BMkappa}
    \kappa_2(\mathbf D)
=
\frac{\max\{1,f_B,f_C,f_D\}}
{\min\{1,f_B,f_C,f_D\}}.
\end{equation}
Moreover, for every $t\in [0,T]$,
\begin{equation}\label{eq:contractivityCond}
\mathbf S(t)^\top \mathbf D + \mathbf D \mathbf S(t) = 0,\quad \mathbf{A}(t)^\top \mathbf D + \mathbf D\mathbf A(t) \preceq -2\alpha\mathbf{D}
\end{equation}
with
\[
    \alpha=
    \min_{X\in\{W,B,C,D\}}\min\{R_1^X,R_2^X\}.
\]
As a consequence, $\mu_2(\mathbf D^{1/2} \mathbf A(t) \mathbf D^{-1/2})\leq -\alpha$.
\end{lemma}
In \eqref{eq:contractivityCond}, $\preceq$ denotes the Loewner partial order on symmetric matrices. We remark that \eqref{eq:BMkappa} simplifies to $\kappa_2(\mathbf D)=1/\min\{f_B,f_C,f_D\}$ when $f_B,f_C,f_D\in (0,1)$ as in our experiments. The proof of Lemma \ref{lemma:BMdiagonalScaling} is given in Appendix~\ref{app:additionalProofs}. For $\mathbf D$ as in Lemma \ref{lemma:BMdiagonalScaling}, define the weighted norm $\|v\|_{\mathbf D}:=\|\mathbf D^{1/2}v\|_2$ induced by the inner product $\langle u,v\rangle_{\mathbf D}:=u^\top\mathbf Dv$, and let $\rho:=\sqrt{\kappa_2(\mathbf D)}$.

We now introduce the two-time flow map associated with the BM system,
whose stability properties are established in the following lemma.
For $0\leq s\leq t\leq T$ and $u\in\mathbb R^{N_d}$, we define
$\Phi(t,s;u)$ as the solution of
\[
\begin{cases}
\partial_t\Phi(t,s;u)=\mathbf A(t)\Phi(t,s;u)+\mathbf C,\\
\Phi(s,s;u)=u.
\end{cases}
\]

\begin{lemma}[Weighted stability]\label{lemma:weightedFlow}\label{lemma:diag}
For every $u,v\in\mathbb R^{N_d}$ and $0\leq s\leq t\leq T$,
the map $\Phi(t,s;\cdot)$ satisfies
\begin{equation}
    \|\Phi(t,s;u)-\Phi(t,s;v)\|_{\mathbf D}
    \leq e^{-\alpha(t-s)}\|u-v\|_{\mathbf D}.
\end{equation}
More generally, if
$g\in L^1([s,t];\mathbb R^{N_d})$
and $w$ is an absolutely continuous solution of
$\dot w=\mathbf A(t)w+g(t)$, then
\begin{equation}\label{eq:forcedEuclideanBound}
    \|w(t)\|_2
    \le
    \rho\left(
    e^{-\alpha(t-s)}\|w(s)\|_2
    +
    \int_s^t e^{-\alpha(t-r)}\|g(r)\|_2\,dr
    \right).
\end{equation}
In particular, the solution of the BM system satisfies
\begin{equation}\label{eq:solutionBoundAbstract}
    \|\mathbf M(t)\|_2
    \le
    \rho\left(
    e^{-\alpha t}\|\mathbf M_0\|_2
    +
    \frac{1-e^{-\alpha t}}{\alpha}\|\mathbf C\|_2
    \right).
\end{equation}
\end{lemma}
\begin{proof}
By Lemma~\ref{lemma:BMdiagonalScaling},
\[
\mu_2\left(
\mathbf D^{1/2}\mathbf A(t)\mathbf D^{-1/2}
\right)\le -\alpha.
\]
Applying the logarithmic-norm perturbation estimate
\cite[Eq.~(1.4)]{Higueras2002-si}
in the weighted norm yields
\[
\|w(t)\|_{\mathbf D}
\le e^{-\alpha(t-s)}\|w(s)\|_{\mathbf D}
+\int_s^t e^{-\alpha(t-r)}
\|g(r)\|_{\mathbf D}\,dr.
\]
The Euclidean estimate follows by norm equivalence.
The contractivity estimate follows by applying the same
argument to the difference of two solutions. The
solution bound follows by taking
$w=\mathbf M$, $g=\mathbf C$, and $s=0$.
\end{proof}

\paragraph{Propagation of numerical errors.}
Recall from \eqref{eq:affine_step} that the numerical
one-step map is affine,
$\Psi_{h,n}(u)=\mathbf E_nu+\mathbf F_n$.
We assume that, for a numerical method of order $p$
and sufficiently regular $\mathbf S(t)$, the local
discretization error satisfies, uniformly in $n$,
\begin{equation}\label{eq:localOrderWeighted}
    \|\mathbf M(t_{n+1})
    -\Psi_{h,n}(\mathbf M(t_n))\|_{\mathbf D}
    \le C_{\mathrm{loc},T}h^{p+1}.
\end{equation}
To control the propagation of these errors, we assume
that the matrices $\mathbf E_n$ satisfy
\begin{equation}\label{eq:discreteContractivity}
    \|\mathbf E_n\|_{\mathbf D}
    :=
    \|\mathbf D^{1/2}\mathbf E_n
    \mathbf D^{-1/2}\|_2
    \le q_h,
\end{equation}
for some $q_h\ge0$ independent of $n$.
Since the one-step map is affine, this is equivalent
to the Lipschitz condition
\[
    \|\Psi_{h,n}(u)-\Psi_{h,n}(v)\|_{\mathbf D}
    \le q_h\|u-v\|_{\mathbf D}.
\]
In particular, the numerical method is nonexpansive
when $q_h\le1$. Since the weighted norm is induced
by an inner product, B-stable Runge--Kutta methods
satisfy this condition for the BM system;
see \cite{DekkerVerwer1984}.

\begin{lemma}[Transfer of local to global error]
\label{lemma:abstractGlobalError}
Let $e_n:=\mathbf M(t_n)-\mathbf M_n$ and $T=Nh$.
Under the preceding assumptions,
\begin{equation}\label{eq:abstractGlobalError}
    \|e_N\|_{\mathbf D}
    \le C_{\mathrm{loc},T}h^{p+1}
    \sum_{j=0}^{N-1}q_h^j.
\end{equation}
Consequently, if $q_h\le1$, then
\[
    \|e_N\|_{\mathbf D}
    \le TC_{\mathrm{loc},T}h^p.
\]
If, for some constants $c,k>0$ independent of $h$,
\[
    q_h\le(1+c\alpha h)^{-k},
\]
then
\begin{equation}\label{eq:strictlyContractiveGlobalError}
    \|e_N\|_{\mathbf D}
    \le
    \frac{C_{\mathrm{loc},T}h^{p+1}}
    {1-(1+c\alpha h)^{-k}}
    =O(h^p).
\end{equation}
\end{lemma}

\begin{proof}
By adding and subtracting
$\Psi_{h,n}(\mathbf M(t_n))$
and using the affine representation, we obtain
\[
\begin{aligned}
    \|e_{n+1}\|_{\mathbf D}
    &\le
    \|\mathbf M(t_{n+1})
    -\Psi_{h,n}(\mathbf M(t_n))\|_{\mathbf D}
    +\|\mathbf E_ne_n\|_{\mathbf D}\\
    &\le C_{\mathrm{loc},T}h^{p+1}
    +q_h\|e_n\|_{\mathbf D}.
\end{aligned}
\]
Since $e_0=0$, iteration gives
\eqref{eq:abstractGlobalError}.
When $q_h\le1$, the sum is bounded by $N=T/h$.
Under the stronger contractivity condition,
the geometric series gives
\[
    \sum_{j=0}^{N-1}q_h^j
    \le \frac{1}{1-(1+c\alpha h)^{-k}}.
\]
The final conclusion follows from
\[
    1-(1+c\alpha h)^{-k}
    =kc\alpha h+O(h^2).
\]
\end{proof}

The preceding estimates distinguish the local error
generated by the integrator from its subsequent propagation.
In particular, strict contractivity prevents the explicit
linear growth with $T$ in the error bound.
Moreover, denoting by $\mathbf E_{\mathrm p}$ the linear
component of the one-pulse propagator $G$ in
\eqref{eq:pulse_prop}, we have
\[
    \|\mathbf E_{\mathrm p}^{\beta}\|_{\mathbf D}
    \le q_h^{\beta n_{\mathrm{seg}}}.
\]
Thus, the same stability estimates control the repeated
application of the numerical pulse propagator.

\paragraph{Stability of representative integrators.}
We now compare the non-expansivity properties of the
numerical methods introduced in the preceding section.
For implicit Euler and the two-stage Radau~IIA method,
the one-step Lipschitz factors satisfy
\[
    q_h^{\mathrm{IE}}\le(1+\alpha h)^{-1},
    \qquad
    q_h^{\mathrm{Radau}}
    \le(1+\alpha h/2)^{-1/2},
\]
respectively; see
\cite{soderlind2024logarithmic,HAIRER1996205}.
Both estimates fall within the strict-contraction
framework of the preceding lemma.
Implicit midpoint is B-stable and therefore satisfies
$q_h^{\mathrm{mid}}\le1$.
The exponential method with frozen coefficients also
preserves strict contractivity, since
$q_h^{\mathrm{exp}}\le e^{-\alpha h}$.

For explicit Euler and classical RK4, nonexpansiveness
requires additional restrictions on the step size.
Indeed, defining
\[
L_T:=\sup_{t\in[0,T]}
\|\mathbf D^{1/2}\mathbf A(t)\mathbf D^{-1/2}\|_2
=\sup_{t\in[0,T]}\|\mathbf A(t)\|_{\mathbf D}.
\]
weighted dissipativity implies the
circle-contractivity condition
\[
    \langle\mathbf A(t)v,v\rangle_{\mathbf D}
    \le -\alpha \|v\|_D^2 \le
    -\frac{\alpha}{L_T^2}
    \|\mathbf A(t)v\|_{\mathbf D}^2.
\]
By the results of Dahlquist and Jeltsch
\cite[Theorem~4.1 and Section~6]{Dahlquist1979GeneralizedDO},
both methods satisfy $q_h\le1$ provided
\begin{equation}\label{eq:explicitEulerRestriction}
    h\le\frac{2\alpha}{L_T^2}.
\end{equation}
These results demonstrate that B-stable methods are
particularly suitable for the considered repeated-pulse propagation since they preserve non-expansiveness without imposing stiffness-dependent step-size restrictions. The impact of this step-size restriction will emerge from the experiments.
\subsection{Explicit Bloch--McConnell error bound for implicit Euler}
The preceding analysis establishes how local discretization errors propagate under suitable stability conditions. We now specialize to implicit Euler to derive an explicit error bound in terms of the BM parameters and the RF waveform. This method provides a particularly simple illustration, since its local defect depends only on the second derivative of the exact solution. The same error-propagation argument applies to higher-order integrators, including Radau~IIA.

Assume $\omega_1\in C^2([0,T])$.\footnote{For continuous, piecewise-$C^2$ waveforms, the analysis can be applied on individual smooth intervals, with the numerical grid aligned with the breakpoints and derivative bounds adjusted at the junctions.} From the block structure of $\mathbf S(t)$ and $\mathbf D$, we have
\[
    \|\dot{\mathbf S}(t)\|_{\mathbf D}
    =|\dot\omega_1(t)|,
    \qquad
    \|\ddot{\mathbf S}(t)\|_{\mathbf D}
    =|\ddot\omega_1(t)|.
\]
Define
\[
    L_{1,T}:=\|\dot\omega_1\|_{L^\infty(0,T)},
    \qquad
    L_{2,T}:=\|\ddot\omega_1\|_{L^\infty(0,T)},
\]
and observe that the initial derivatives satisfy
\[
    \dot{\mathbf M}(0)
    =\mathbf A(0)\mathbf M_0+\mathbf C,\quad
    \ddot{\mathbf M}(0)
    =\dot{\mathbf S}(0)\mathbf M_0
    +\mathbf A(0)\dot{\mathbf M}(0).
\]

\begin{theorem}[Implicit Euler error for Bloch--McConnell]
\label{thm:BMimplicitEulerError}
Let $\mathbf M$ solve the BM equation on $[0,T]$ under the preceding assumptions. Define
\begin{equation}\label{eq:BMexplicitConstants}
\begin{aligned}
    X_T
    &:=
    \max\left\{
    \|\mathbf M_0\|_{\mathbf D},
    \frac{\|\mathbf C\|_{\mathbf D}}{\alpha}
    \right\},\\
    V_T
    &:=
    \max\left\{
    \|\dot{\mathbf M}(0)\|_{\mathbf D},
    \frac{L_{1,T}}{\alpha}X_T
    \right\},\\
    E_T^{\mathrm{bd}}
    &:=
    \max\left\{
    \|\ddot{\mathbf M}(0)\|_{\mathbf D},
    \frac{L_{2,T}X_T+2L_{1,T}V_T}{\alpha}
    \right\}.
\end{aligned}
\end{equation}
Then the implicit Euler approximation $\mathbf M_N$, computed with uniform step size $h=T/N$, satisfies
\begin{equation}\label{eq:BMimplicitEulerError}
    \|\mathbf M_N-\mathbf M(T)\|_{\mathbf D}
    \le
    \frac{h}{2\alpha}
    \left(1-(1+\alpha h)^{-N}\right)
    E_T^{\mathrm{bd}}\le
    \frac{h}{2\alpha}E_T^{\mathrm{bd}}.
\end{equation}
\end{theorem}

\begin{proof}
Differentiating the BM equation gives
\[
    \ddot{\mathbf M}
    =\mathbf A(t)\dot{\mathbf M}
    +\dot{\mathbf S}(t)\mathbf M,\quad
    \dddot{\mathbf M}
    =\mathbf A(t)\ddot{\mathbf M}
    +2\dot{\mathbf S}(t)\dot{\mathbf M}
    +\ddot{\mathbf S}(t)\mathbf M.
\]
Recall from Lemma~\ref{lemma:weightedFlow} that a solution of $\dot w=\mathbf A(t)w+g(t)$, with $\|g(t)\|_{\mathbf D}\le G$, satisfies
\[
\|w(t)\|_{\mathbf D}\le e^{-\alpha t}\|w(0)\|_{\mathbf D}
    +\frac{1-e^{-\alpha t}}{\alpha}G
    \le
    \max\left\{
    \|w(0)\|_{\mathbf D},
    \frac{G}{\alpha}
    \right\}.
\]
Applying this estimate successively to $\mathbf M$, $\dot{\mathbf M}$, and $\ddot{\mathbf M}$, together with the bounds on $\dot{\mathbf S}$ and $\ddot{\mathbf S}$, yields
\[
    \sup_{t\in[0,T]}\|\mathbf M(t)\|_{\mathbf D}
    \le X_T,\quad 
    \sup_{t\in[0,T]}\|\dot{\mathbf M}(t)\|_{\mathbf D}
    \le V_T,\quad 
    \sup_{t\in[0,T]}\|\ddot{\mathbf M}(t)\|_{\mathbf D}
    \le E_T^{\mathrm{bd}}.
\]
By the fundamental theorem of calculus, we have
\[
\mathbf M(t_{n+1})-\mathbf M(t_n)-h\dot{\mathbf M}(t_{n+1})=\int_{t_n}^{t_{n+1}}\left(\dot{\mathbf{M}}(s)-\dot{\mathbf{M}}(t_{n+1})\right)\mathrm ds=-\int_{t_n}^{t_{n+1}}\ddot{\mathbf{M}}(s)(s-t_n)\mathrm ds,
\]
and thus the local residual of implicit Euler satisfies
\[
    \|\mathbf M(t_{n+1})-\mathbf M(t_n)
    -h\dot{\mathbf M}(t_{n+1})\|_{\mathbf D}
    \le\frac{h^2}{2}E_T^{\mathrm{bd}}.
\]
Since the local error satisfies
\[
\left(I-h \mathbf{A}(t_{n+1})\right)\left(\mathbf M(t_{n+1})-\Psi_{h,n}(\mathbf M(t_n))\right) = \mathbf M(t_{n+1})-\mathbf M(t_n)-h \dot{M}(t_{n+1}),
\]
its weighted norm is bounded by
\[
    \|\mathbf M(t_{n+1})
    -\Psi_{h,n}(\mathbf M(t_n))\|_{\mathbf D}
    \le
    \frac{q_hh^2}{2}E_T^{\mathrm{bd}},
    \qquad
    q_h=(1+\alpha h)^{-1}.
\]
The result follows directly from Lemma~\ref{lemma:abstractGlobalError}, using $q_h/(1-q_h)=1/(\alpha h)$.
\end{proof}
For Radau~IIA, the same global error-propagation argument applies with a fourth-order local defect, yielding third-order convergence. Obtaining an analogous explicit constant requires bounding higher derivatives of the solution and, consequently, higher derivatives of the RF waveform. Since this does not change the qualitative conclusions of the analysis, we omit the corresponding expressions.
\section{Numerical experiments}\label{sec:numericalExperiments}

The numerical study separates two errors for the Bloch-McConnell system and the inverse problem \eqref{eq:inverse_problem}. First, we assess the time-discretization error for the stiff, periodically forced forward ODE. Second, we insert the same discretizations into the parameter field reconstruction and measure the error in \(\hat{\boldsymbol\theta}\). A small residual of the observation map alone does not imply that \(\boldsymbol\theta\) is recovered, and the cost of one forward solve is distinct from the cost of optimizing the INR.

\subsection{Experimental setting and error measures}
\label{sec:experimentalSetting}

\paragraph{Synthetic parameter-identification benchmark.}
We specialize to the four-pool system of Section~\ref{sec:blochMcConnell} on a discrete spatial lattice of size \(128\times128\), restricted to a valid index set \(\mathcal{I}\) with \(|\mathcal{I}|=5736\) elements. At each \(\mathbf{p}\in\mathcal{I}\), the observation consists of \(K=121\) samples of the forward map \(\mathcal{F}(\boldsymbol\theta(\mathbf{p});\Delta\omega_m)\) at equally spaced offsets \(\Delta\omega_m\in[-6,6]\) (in the ppm scale of the motivating CEST setting). The non-autonomous forcing \(\omega_1(t)\) is a train of identical Gaussian pulses of total duration \(T_{\mathrm{sat}}=2\,\mathrm{s}\) and peak amplitude \(1.64\,\mu\mathrm{T}\), followed by a free-evolution interval of length \(t_d=6.5\,\mathrm{ms}\). The number of forcing periods is \(\beta\in\{1,2,5,10,20\}\), so that each period has length \(t_{\mathrm{p}}=T_{\mathrm{sat}}/\beta\) and the integrator step size is
\[
h=\frac{t_{\mathrm{p}}}{n_{\mathrm{seg}}}=\frac{T_{\mathrm{sat}}}{\beta\,n_{\mathrm{seg}}}.
\]
Observations are synthetic data associated with a known ground-truth parameter field \(\boldsymbol\theta^\dagger\).

The relaxation rates and resonance offsets of the four pools are held fixed (Table~\ref{tab:poolConstants}). The ground-truth parameters of pools \(B\) and \(C\) vary across the four quadrants (Table~\ref{tab:phantomParameters}). We use pool \(D\) to model a spatially uniform magnetization transfer (MT) background in this phantom. We therefore set \(f_D=0.15\) and \(k_{DW}=30\,\mathrm{s}^{-1}\) in all four quadrants to test whether variations in pools \(B\) and \(C\) induce spurious spatial contrast in the recovered MT maps. Both MT parameters are estimated at each pixel without imposing spatial uniformity. These values enter only the construction of \(\boldsymbol\theta^\dagger\) and the evaluation of reconstruction error, not the training objective.

\begin{table}[ht]
\centering
\caption{Fixed coefficients in the four-pool Bloch-McConnell system.}
\label{tab:poolConstants}
\begin{tabular}{c@{\qquad}ccc}
\toprule
Pool & \(T_1\) (s) & \(T_2\) (s) & \(\omega_r\) (ppm)\\
\midrule
\(W\) & \(1.0\) & \(4.0\times10^{-2}\) & \(0\)\\
\(B\) & \(1.0\) & \(1.0\times10^{-1}\) & \(3.5\)\\
\(C\) & \(1.3\) & \(5.0\times10^{-3}\) & \(-3.5\)\\
\(D\) & \(1.0\) & \(4.0\times10^{-5}\) & \(-2.5\)\\
\bottomrule
\end{tabular}
\end{table}

\begin{table}[ht]
\centering
\caption{Left: water-pool equilibrium map \(M_0\) on the \(128\times128\) ROI (\(|\mathcal{I}|=5736\)), with quadrant indices matching the table. Right: ground-truth values of \(\boldsymbol\theta^\dagger\) on the four spatial quadrants. Exchange rates are in \(\mathrm{s}^{-1}\) and fractions are relative to pool \(W\).}
\begin{minipage}[c]{0.30\textwidth}
\centering
\includegraphics[width=\linewidth]{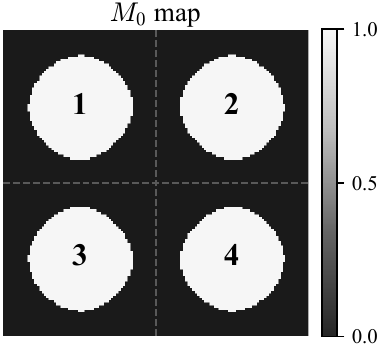}
\end{minipage}
\hfill
\begin{minipage}[c]{0.66\textwidth}
\centering
\small
\begin{tabular}{c@{\quad}cccccc}
\toprule
Quadrant & \(f_B\) & \(k_{BW}\) & \(f_C\) & \(k_{CW}\) &
\(f_D\) & \(k_{DW}\)\\
\midrule
1  & 0.01 & 20 & 0.05 & 40 & 0.15 & 30\\
2 & 0.02 & 30 & 0.03 & 30 & 0.15 & 30\\
3  & 0.03 & 40 & 0.02 & 20 & 0.15 & 30\\
4 & 0.04 & 50 & 0.01 & 10 & 0.15 & 30\\
\bottomrule
\end{tabular}
\end{minipage}
\label{tab:phantomParameters}
\end{table}

\paragraph{Forward discretization test.}
To isolate the ODE integration error, we fix a single spatial location and take the componentwise mean of Table~\ref{tab:phantomParameters} as \(\boldsymbol\theta\).
The forced system is solved independently at each of the \(K=121\) offsets \(\Delta\omega_m\in[-6,6]\) used by the inverse problem. A reference terminal state \(\mathbf M_{\mathrm{ref}}(T;\Delta\omega_m)\) at the readout time \(T=T_{\mathrm{sat}}+t_d\) is obtained at every offset by adaptive \textit{RK45} with relative and absolute tolerances \(10^{-12}\) via \texttt{solve\_ivp} function in the SciPy library \cite{2020SciPy-NMeth}. We report the mean relative endpoint error
\begin{equation}\label{eq:forwardMetric}
E_{\mathrm{end}}
=
\frac1K\sum_{m=1}^K
\frac{\|\mathbf M_h(T;\Delta\omega_m)-\mathbf M_{\mathrm{ref}}(T;\Delta\omega_m)\|_2}
{\|\mathbf M_{\mathrm{ref}}(T;\Delta\omega_m)\|_2},
\end{equation}
where \(\mathbf M_h\) denotes the numerical solution with step size \(h\).

This choice matches the structure of the inverse problem: the discrete forward map enters \eqref{eq:inverse_problem} through the collection \(\{\mathcal{F}(\boldsymbol\theta;\Delta\omega_m)\}_{m=1}^K\), each of which depends on the terminal magnetization at the corresponding offset (specifically \(M_z^W(T;\Delta\omega_m)\)). The global error bounds of Section~\ref{sec:theoreticalError} likewise control final-time states. The relative normalization removes dependence on the absolute scale of \(\mathbf M(T;\Delta\omega_m)\), and averaging over the offset grid makes the comparison uniform across step sizes and integrators while retaining all metabolite-specific spectral contributions.

The compared one-step methods are explicit Euler, Runge--Kutta of order four (RK4), implicit Euler, implicit midpoint, a frozen-coefficient matrix exponential step, and two-stage Radau~IIA, all applied to the same forced affine ODE and free
evolution at each \(\Delta\omega_m\).

\paragraph{Inverse error measures and optimization.}
Let \(\theta_j\), \(j=1,\ldots,6\), denote the components of \(\boldsymbol\theta\) in
\eqref{eq:theta_six}. All inverse errors are evaluated at every pixel of the
region of interest \(\mathcal{I}\) (\(|\mathcal{I}|=5736\)). Define
\begin{equation}\label{eq:inverseMetrics}
\varepsilon_j(\mathbf{p})
=100\frac{|\hat\theta_j(\mathbf{p})-\theta_j^\dagger(\mathbf{p})|}
{|\theta_j^\dagger(\mathbf{p})|},
\qquad
\bar\varepsilon_j=\frac1{|\mathcal{I}|}\sum_{\mathbf{p}\in\mathcal{I}}\varepsilon_j(\mathbf{p}),
\qquad
E_{\mathrm{mean}}=\frac16\sum_{j=1}^6\bar\varepsilon_j,
\qquad
E_{\max\text{-}\mathrm{avg}}
=\max_{1\le j\le6}\bar\varepsilon_j.
\end{equation}
Heat maps and trade-off plots report \(E_{\max\text{-}\mathrm{avg}}\), i.e., a maximum over six spatially averaged parameter errors. 

Unless otherwise specified, the default inverse solver uses Radau~IIA with \(n_{\mathrm{seg}}=100\), as it well balances accuracy and computational cost. The INR of Section~\ref{sec:inrParameterization} uses non-overlapping mini-batches of about \(5\%\) of \(\mathcal{I}\) so that every index is visited once per epoch, and with all \(K=121\) offsets in every epoch. Training times are wall-clock times of this optimization on a single NVIDIA RTX~5090 GPU.

\subsection{Accuracy and cost of the discrete forward map}
\label{sec:forwardExperiments}

\begin{figure}[htbp]
\centering
\includegraphics[width=1.0\linewidth]{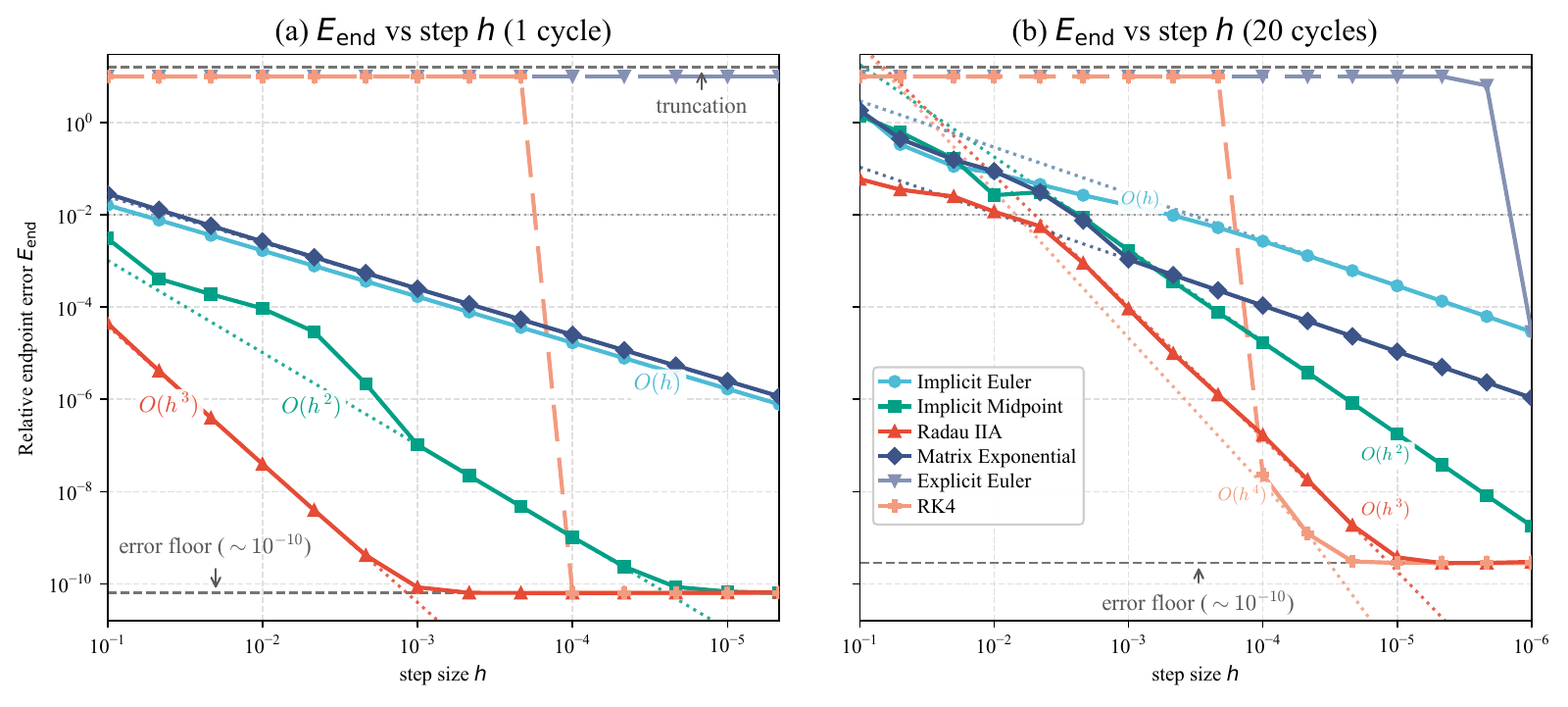}
\caption{Relative endpoint error \eqref{eq:forwardMetric} versus the step size \(h\) for (a) \(\beta=1\) and (b) \(\beta=20\) forcing periods. Non-finite or strongly divergent explicit solutions are truncated. The grey dotted line marks \(E_{\mathrm{end}}=1\%\) and the annotated slopes indicate reference method orders.}
\label{fig:forwardConvergence}
\end{figure}

Figure~\ref{fig:forwardConvergence} shows \(E_{\mathrm{end}}\) as a function of \(h\) for \(\beta=1\) and \(\beta=20\). Explicit Euler is outside its useful stability range over most of the plotted grid. Once a convergent regime is reached, implicit Euler and the frozen-coefficient exponential show first-order behavior, while implicit midpoint shows a second, and Radau~IIA shows a third-order behavior until the reference-error floor is reached. These observations agree with the local-to-global error mechanism in Section~\ref{sec:theoreticalError}.

\begin{figure}[htbp]
\centering
\includegraphics[width=1.0\linewidth]{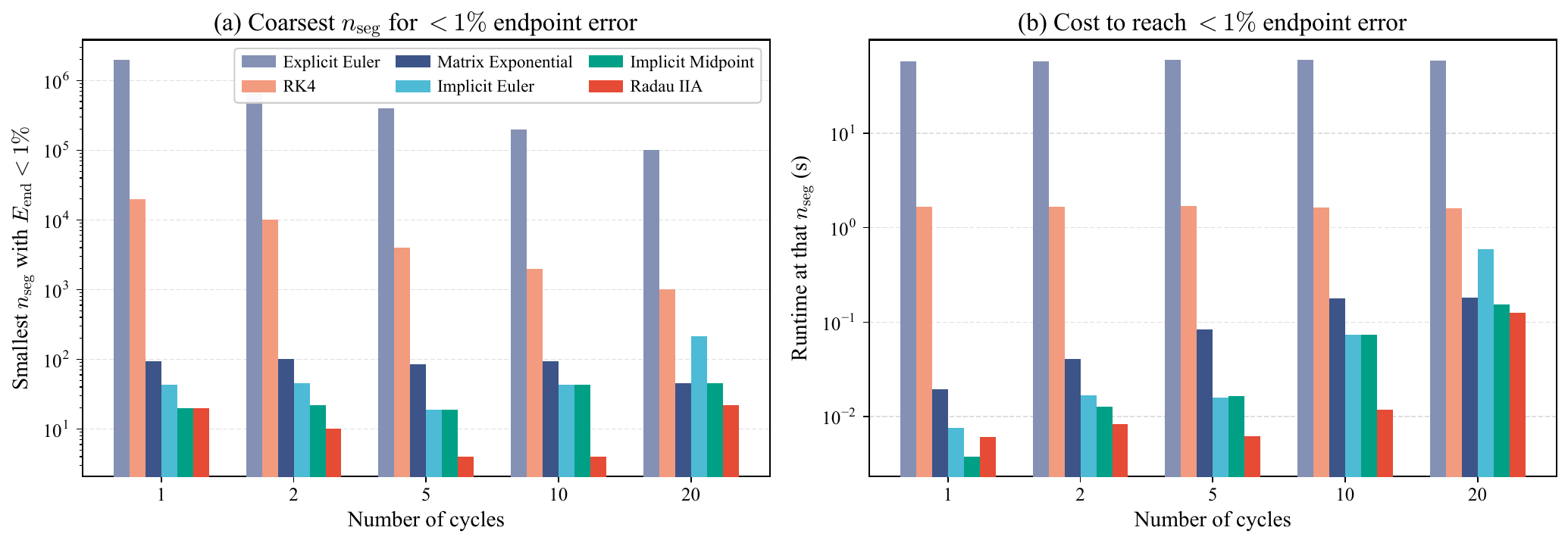}
\caption{Cost of attaining \(E_{\mathrm{end}}<1\%\) on the sampled temporal grids: (a) smallest admissible \(n_{\mathrm{seg}}\) and (b) runtime under that temporal grid.}
\label{fig:forwardCost}
\end{figure}

\begin{figure}[htbp]
\centering
\includegraphics[width=1.0\linewidth]{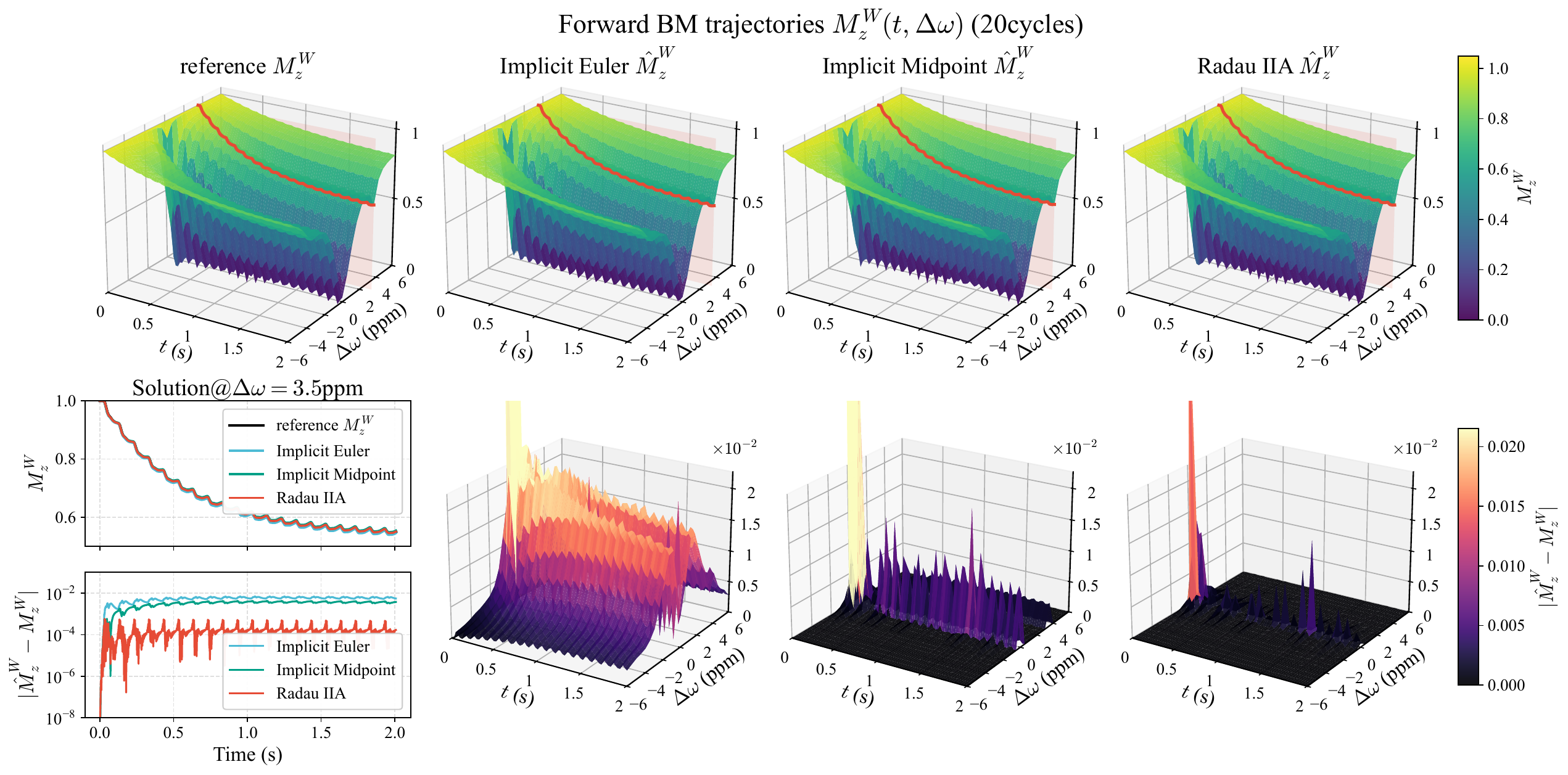}
\caption{Frequency-temporal trajectories of \(M_z^W\) for \(\beta=20\) and \(n_{\mathrm{seg}}=50\). Upper surfaces: reference, implicit Euler, implicit midpoint, and Radau~IIA over time \(t\) and offset \(\Delta\omega\). Lower panels: slice at \(\Delta\omega=3.5\)~ppm and absolute error surfaces.}
\label{fig:forwardTrajectory}
\end{figure}

Figure~\ref{fig:forwardCost}~(a) reports the smallest \(n_{\mathrm{seg}}\) on the sampled grid for which \(E_{\mathrm{end}}<1\%\), together with the runtime of that forward integration in Figure~\ref{fig:forwardCost}~(b). In particular, taking \(\beta=20\) as an example, Radau~IIA reaches the threshold at \(n_{\mathrm{seg}}=22\), whereas implicit midpoint, the matrix exponential, and implicit Euler require \(46\), \(46\), and \(215\) segments, respectively. RK4 and explicit Euler require \(1000\) and \(100000\) segments on the same test. For a single-offset forward-solve, the corresponding measured runtimes are \(0.125\), \(0.155\), \(0.180\), \(0.595\), \(1.62\), and \(59.0\) seconds. Figure~\ref{fig:forwardTrajectory} gives a complementary trajectory-level view for \(\beta=20\) and \(n_{\mathrm{seg}}=50\). It visualizes \(M_z^W\) over time and offset for the three best-performing methods. The error surfaces show close agreement across the entire domain for Radau~IIA, as reflected along its representative trajectory at \(\Delta\omega=3.5\)~ppm.

\subsection{Parameter recovery and discretization sensitivity of the inverse problem}
\label{sec:inverseDiscretization}

The forward and inverse experiments are linked because BM-INR is trained through exactly the discrete map studied in Section~\ref{sec:forwardExperiments}: for given \((\beta,n_{\mathrm{seg}})\), the fitted spectra are \(\mathcal{F}_{n_{\mathrm{seg}}}(\hat{\boldsymbol\theta};\Delta\omega_m)\), assembled from the pulse propagator \(G^\beta\) in \eqref{eq:train_prop}, so that the forward discretization error enters \eqref{eq:inverse_problem} as a model error. The two tests are nevertheless not interchangeable for two reasons. First, \(E_{\mathrm{end}}\) measures the full state at a fixed \(\boldsymbol\theta\) and is dominated by the water pool, whereas the information about \(\boldsymbol\theta\) is formed by solute contrasts contribute only few percent to the signal. A model error that is small in the sense of \eqref{eq:forwardMetric} can therefore be large relative to these contrasts, and it is further amplified by the conditioning of the parameter-to-data map. Second, the recovered field also depends on the INR representation, the regularization in \eqref{eq:loss}, and the optimization process, none of which enters the forward test. The inverse experiments thus test whether forward accuracy transfers to parameter recovery.

\begin{figure}[ht]
\centering
\includegraphics[width=0.98\textwidth]{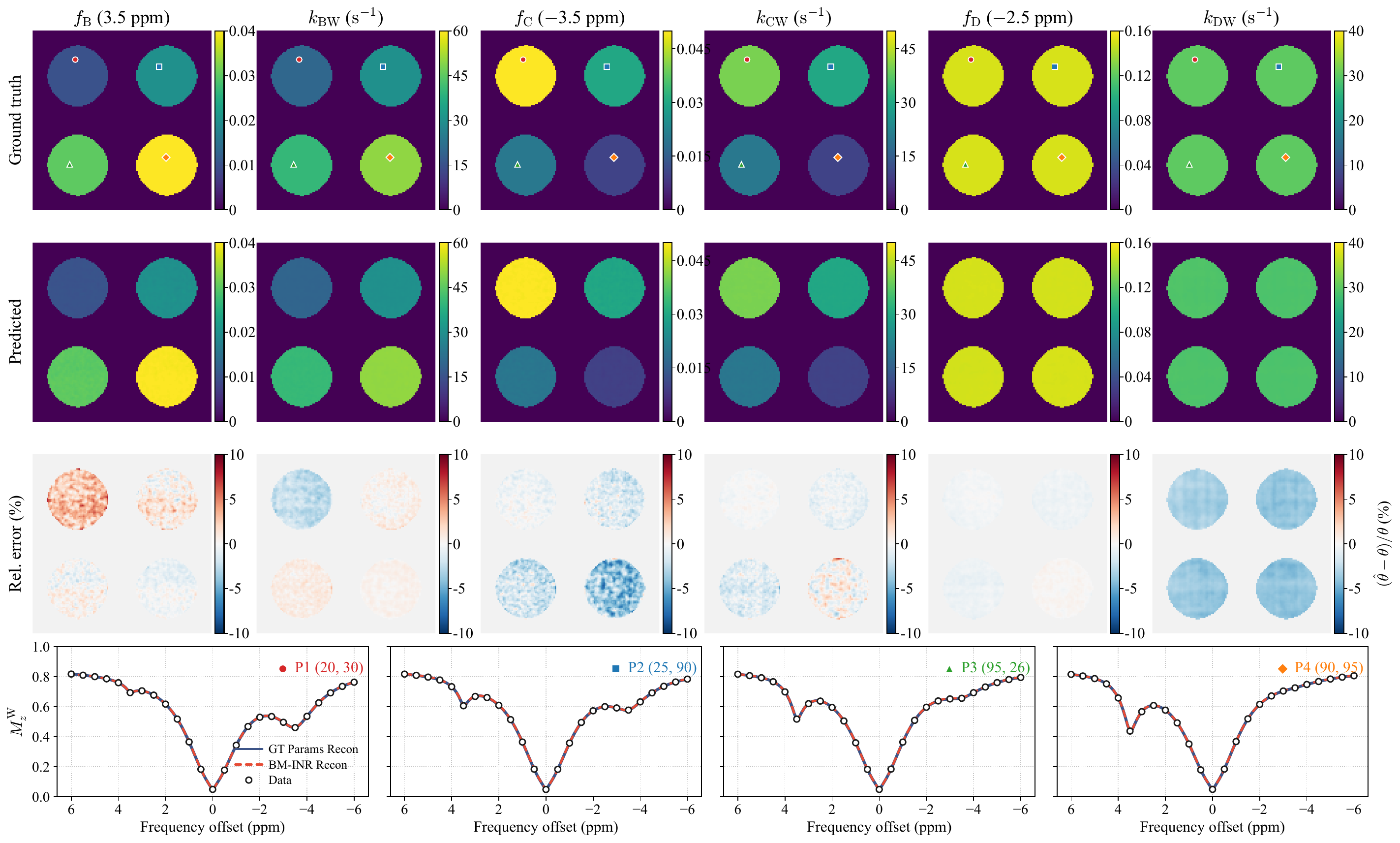}
\caption{Representative inverse reconstruction for \(\beta=10\), Radau~IIA, \(n_{\mathrm{seg}}=100\), and \(20\) epochs. Upper maps: ground truth, predicted \(\hat{\boldsymbol\theta}\), and pointwise relative error on \(\mathcal{I}\). Bottom block: observed and reconstructed Z-spectra \(Z=M_z^W\) (normalized units, \(M_0^W=1\)) at probes P1--P4. Relative-error color scale capped at \(10\%\).}
\label{fig:inverseMaps}
\end{figure}

\begin{figure}[ht]
\centering
\includegraphics[width=1.0\textwidth]{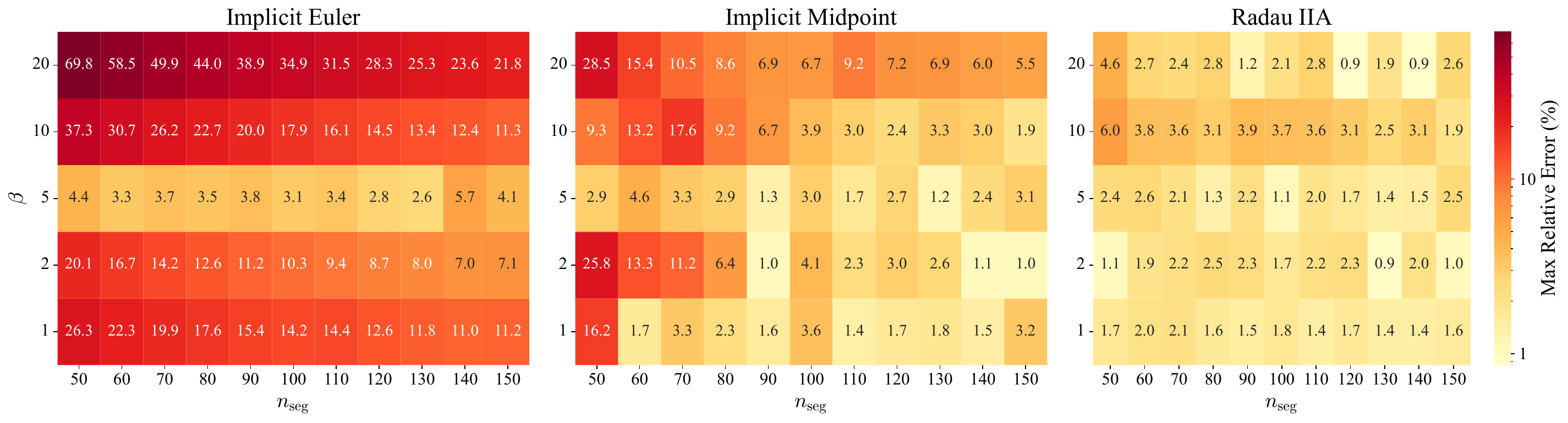}
\caption{Inverse error \(E_{\max\text{-}\mathrm{avg}}\) from \eqref{eq:inverseMetrics} over the number of forcing periods \(\beta\) and the temporal resolution \(n_{\mathrm{seg}}\) for implicit Euler, implicit midpoint, and Radau~IIA. Logarithmic color scale.}
\label{fig:inverseHeatmap}
\end{figure}

\paragraph{A representative reconstruction.}
Figure~\ref{fig:inverseMaps} shows a reconstruction for \(\beta=10\), Radau~IIA, and \(n_{\mathrm{seg}}=100\), with \(E_{\mathrm{mean}}=1.53\%\) and \(E_{\max\text{-}\mathrm{avg}}=3.73\%\). This is the run with the same configuration as the corresponding cell of Figure~\ref{fig:inverseHeatmap}. The INR recovers the four piecewise-constant regions, and all six parameters are estimated accurately. The recovered \(k_{DW}\) map shows no visible quadrant pattern despite the variations in pools \(B\) and \(C\). Pool \(D\) (\(T_2=40\,\mu\mathrm{s}\)) models the broad spectral background characteristic of semi-solid MT~\cite{zaiss2015combined}. The spectra in the lower block agree closely at all four probe pixels \(P1=(20,30)\), \(P2=(25,90)\), \(P3=(95,26)\), and \(P4=(90,95)\), one per region. The reconstruction is therefore consistent in both parameter space and data space.

\paragraph{Robustness across pulse trains and temporal grids.}
Figure~\ref{fig:inverseHeatmap} compares not only the effects of the forcing period count \(\beta\) and temporal resolution \(n_{\mathrm{seg}}\), but also how strongly each integrator responds to changes in these two variables. Implicit Euler improves most systematically under refinement, but retains a strong dependence on \(\beta\): at the default \(n_{\mathrm{seg}}=100\), its error ranges from \(3.12\%\) for \(\beta=5\) to \(34.91\%\) for \(\beta=20\), and even at \(n_{\mathrm{seg}}=150\) the latter remains \(21.84\%\). Implicit midpoint removes much of this persistent first-order bias, but is sensitive on coarse grids and is locally nonmonotone in \(n_{\mathrm{seg}}\). At \(n_{\mathrm{seg}}=50\), its error varies from \(2.92\%\) to \(28.49\%\) over \(\beta\), and at no sampled \(n_{\mathrm{seg}}\) do all five pulse-train settings fall below \(5\%\). Radau~IIA is markedly less sensitive to either variable. Its errors over the full \(5\times11\) grid lie between \(0.86\%\) and \(5.99\%\), and at \(n_{\mathrm{seg}}=100\), all five values of \(\beta\) lie in the range \(1.09\%\)--\(3.73\%\). Equivalently, the \(5\%\) bar is met in \(54\) of \(55\) Radau~IIA runs, compared with \(34\) for implicit midpoint and \(10\) for implicit Euler. For both implicit Euler and implicit midpoint, \(\beta=5\) is the easiest case and \(\beta=20\) the hardest, whereas Radau~IIA shows little sensitive dependence on \(\beta\). Pulse-train length and discretization, therefore, cannot be assessed independently of the solver. Thus, the principal advantage of Radau~IIA in the inverse problem is robustness across protocols and temporal grids, rather than merely low error in a single selected configuration.

\begin{figure}[!htbp]
\centering
\includegraphics[width=0.6\linewidth]{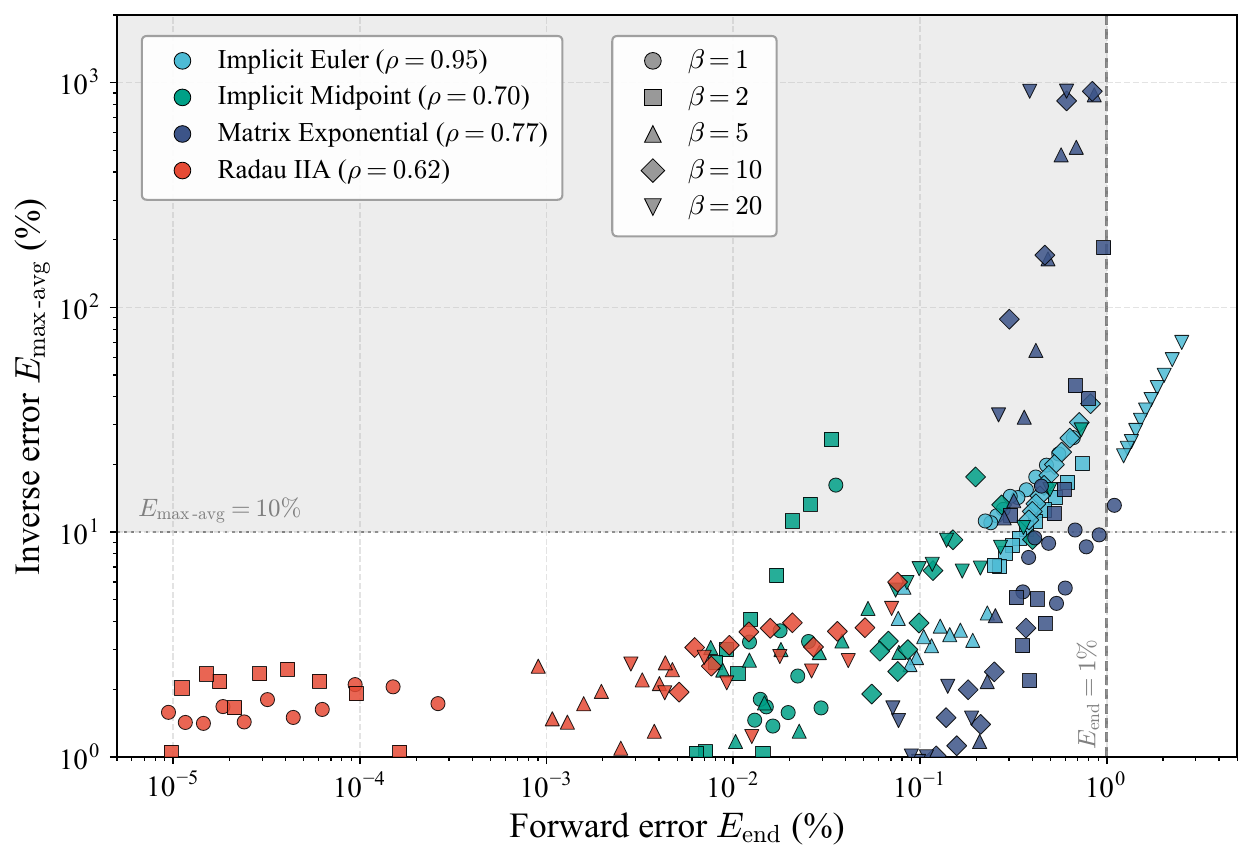}
\caption{Forward endpoint error \(E_{\mathrm{end}}\) versus inverse error \(E_{\max\text{-}\mathrm{avg}}\) for all \(220\) runs of the inverse sweep (\(\beta\in\{1,2,5,10,20\}\), \(n_{\mathrm{seg}}=50,\ldots,150\)). For each run,
\(E_{\mathrm{end}}\) is interpolated log-log in \(n_{\mathrm{seg}}\) from the forward sweep of Section~\ref{sec:forwardExperiments}. Colors denote solvers, with the Spearman rank correlation \(\rho\) per solver, while markers denote \(\beta\). The shaded region contains runs that meet the forward tolerance \(E_{\mathrm{end}}<1\%\) but have \(E_{\max\text{-}\mathrm{avg}}>10\%\).}
\label{fig:forwardVsInverse}
\end{figure}

\paragraph{Forward accuracy is necessary but not sufficient.}
Figure~\ref{fig:forwardVsInverse} next relates the inverse reconstruction to the forward error \(E_{\mathrm{end}}\) of Section~\ref{sec:forwardExperiments}, pairing in \(n_{\mathrm{seg}}\) to every cell of the inverse sweep. The two errors are clearly related: over the \(220\) runs of the four solvers used inside BM-INR, their Spearman rank correlation is \(0.80\), and within implicit Euler, the matrix exponential, and implicit midpoint, the inverse error grows with the forward error (\(\rho=0.95\), \(0.77\), and \(0.70\)), whereas it varies only weakly for Radau~IIA (\(\rho=0.62\)). Forward accuracy alone, however, does not guarantee a precise inversion. Of the \(208\) runs with \(E_{\mathrm{end}}<1\%\), \(60\) still have \(E_{\max\text{-}\mathrm{avg}}>10\%\) (shaded region), so a tolerance chosen for the ODE alone would select temporal grids that are too coarse for parameter identification. The figure also shows that the solvers occupy different parts of the plane at the same forward error. Around \(E_{\mathrm{end}}\approx0.1\%\), for instance, the inverse errors of the different solvers span more than an order of magnitude. Finally, \(50\) of the \(55\) Radau~IIA runs form a nearly flat band at \(1\%\)--\(4\%\) of \(E_{\max\text{-}\mathrm{avg}}\) spread over almost four orders of magnitude of \(E_{\mathrm{end}}\). Hence, the size of the gap between forward and inverse accuracy depends on the integrator.

\begin{figure}[ht]
\centering
\includegraphics[width=0.99\textwidth]{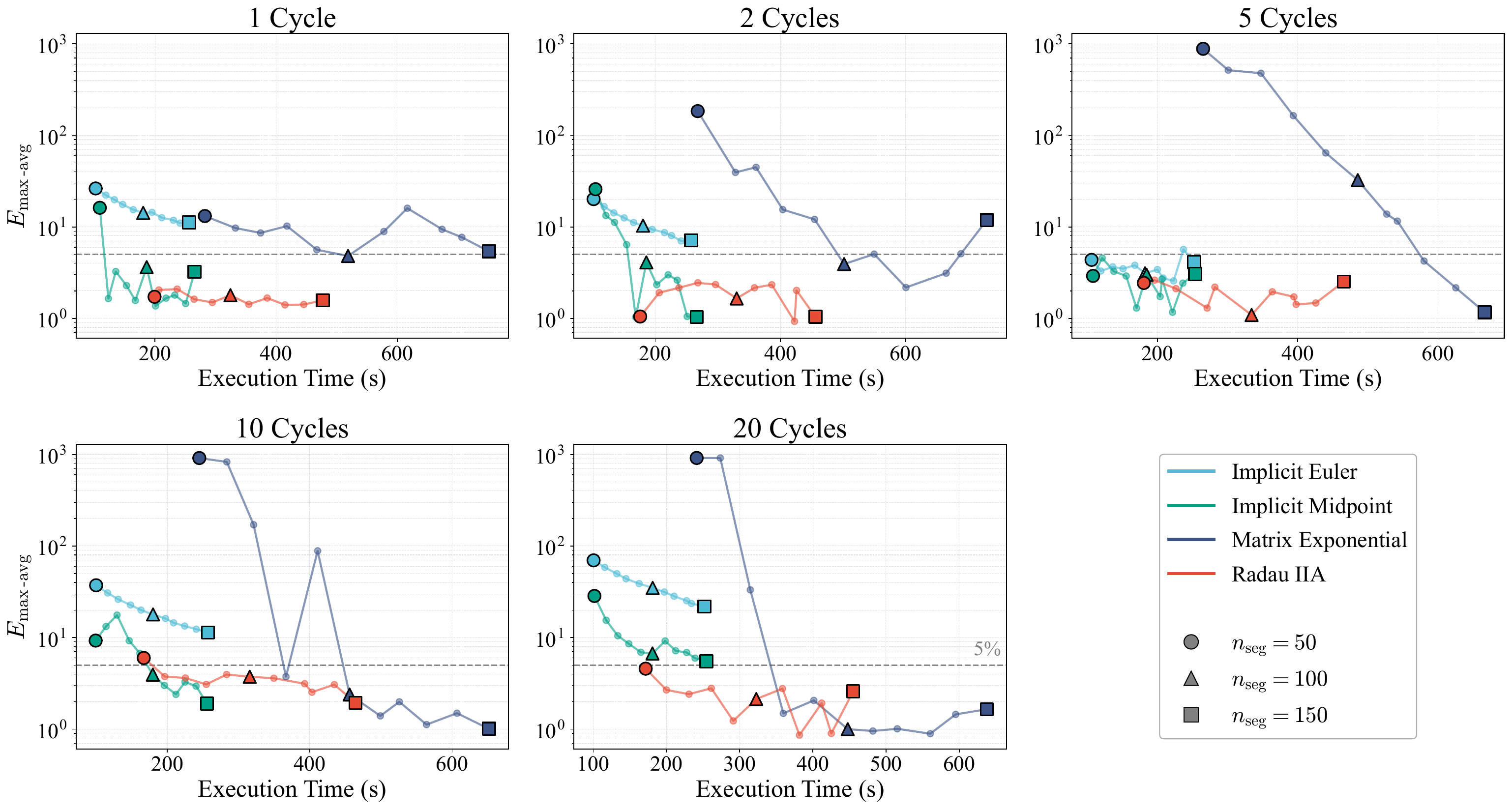}
\caption{Training time versus \(E_{\max\text{-}\mathrm{avg}}\) for \(\beta\in\{1,2,5,10,20\}\). Markers highlight \(n_{\mathrm{seg}}\in\{50,100,150\}\). The \(5\%\) line is a numerical reference for reading the plot.}
\label{fig:inverseTradeoff}
\end{figure}

\paragraph{Accuracy versus training cost.}
Thanks to the fast propagator~\eqref{eq:train_prop}, the training time of the implicit schemes depends on \(n_{\mathrm{seg}}\) but hardly on \(\beta\). For implicit Euler at \(n_{\mathrm{seg}}=100\) it ranges only from \(180\) sec to \(182\) sec over all \(\beta\). Figure~\ref{fig:inverseTradeoff} also shows the price of accuracy. Training time grows roughly linearly in \(n_{\mathrm{seg}}\). Individual configurations of the cheaper schemes can be more efficient: implicit Euler at \(\beta=5\) and implicit midpoint at \(\beta=1\) and \(5\), each with \(n_{\mathrm{seg}}\le80\), reach \(E_{\max\text{-}\mathrm{avg}}<5\%\) at a lower training time than any Radau~IIA run. These advantages, however, depend on \(\beta\) and \(n_{\mathrm{seg}}\). Over the whole grid, implicit Euler stays below \(5\%\) in only \(10\) of \(55\) runs and implicit midpoint in \(34\), whereas Radau~IIA does so in \(54\). A single well-placed configuration of another solver can occasionally match or undercut the best Radau~IIA run for an individual \(\beta\), but only Radau~IIA keeps the error uniformly low over the whole \((\beta,n_{\mathrm{seg}})\) grid. Since refinement does not reduce the error monotonically for any solver, \(n_{\mathrm{seg}}=100\) is a conservative working resolution rather than an optimum: \(E_{\max\text{-}\mathrm{avg}}\) of Radau~IIA is already below \(5\%\) for every \(\beta\) from \(n_{\mathrm{seg}}=60\) on.

\paragraph{Implications for BM-INR.}
These observations lead to three conclusions for the framework. First, the time integrator is a modeling decision rather than an implementation detail: at comparable training time of about \(180\) sec, Radau~IIA with \(n_{\mathrm{seg}}=50\) attains a lower \(E_{\max\text{-}\mathrm{avg}}\) than implicit Euler with \(n_{\mathrm{seg}}=100\) for every \(\beta\) (\(1.1\%\)--\(6.0\%\) versus \(3.1\%\)--\(34.9\%\)). Second, combining L-stability with higher order allows a single temporal resolution to be used for all tested pulse-train lengths, without retuning \(n_{\mathrm{seg}}\) per protocol. Third, with Radau~IIA at \(n_{\mathrm{seg}}\ge100\), the residual error is set by the representation and the optimization. Further improvements should therefore target the INR architecture, the regularization, or the optimizer rather than finer temporal grids.

\subsection{Aggregate solver view and scope}
\label{sec:aggregateComparison}

\begin{figure}[ht]
\centering
\includegraphics[width=0.92\textwidth]{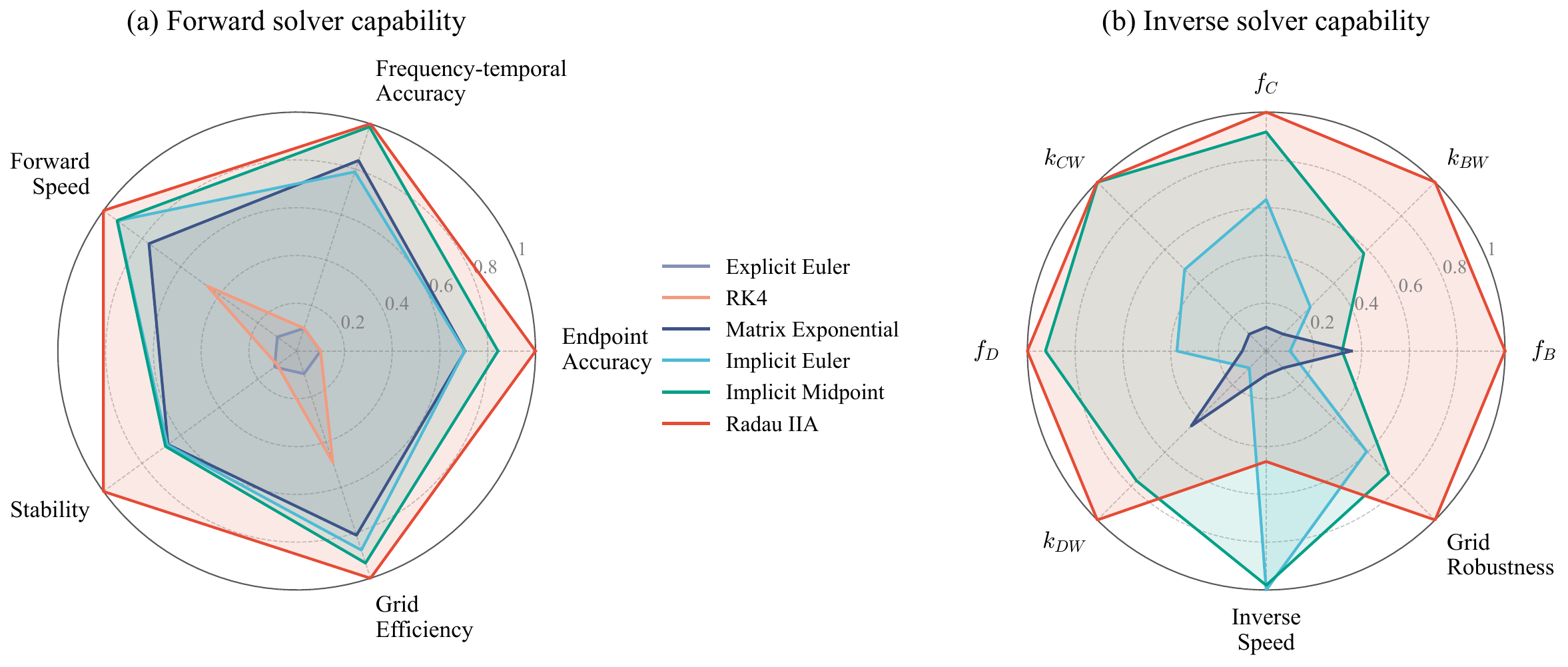}
\caption{Normalized solver capabilities for (a) the forward ODE test and
(b) the inverse reconstruction test. Axes are normalized independently within
each panel to \([0.1,1]\). Explicit Euler and RK4 are omitted from (b)
because unstable or prohibitively fine grids were not used inside the INR
loop.}
\label{fig:solverRadar}
\end{figure}

Figure~\ref{fig:solverRadar} condenses the forward and inverse experiments into one capability chart per problem. Each axis is built from a raw quantity \(a\), an error expressed as a fraction or a time in seconds, which is mapped to \(-\log_{10}a\) so that larger is better and then min--max normalized to \([0.1,1]\) across the solvers of the panel. The five axes of panel (a) are defined as follows.
\begin{itemize}
\item \emph{Endpoint accuracy}: median of \(E_{\mathrm{end}}\) over \(\beta\) and \(n_{\mathrm{seg}}=50,100,150\). Non-finite or divergent solutions use the same error cap as the frequency--temporal axis.
\item \emph{Frequency--temporal accuracy}: median of \(\lvert M_z^W-M_{z,\mathrm{ref}}^W\rvert\) across \(\beta\) and \(n_{\mathrm{seg}}=50,100,150\). Each setting uses the full offset grid and \(80\) common time samples. Non-finite or divergent surfaces are assigned the common error cap before aggregation.
\item \emph{Forward speed}: median over \(\beta\) of the single-offset runtime needed to reach \(E_{\mathrm{end}}<1\%\) (Figure~\ref{fig:forwardCost}(b)).
\item \emph{Grid efficiency}: median over \(\beta\) of the smallest \(n_{\mathrm{seg}}\) with \(E_{\mathrm{end}}<1\%\) (Figure~\ref{fig:forwardCost}(a)).
\item \emph{Stability}: variance of \(E_{\mathrm{end}}\) over all sampled \((\beta,n_{\mathrm{seg}})\), with diverged values capped. A small variance indicates an error that stays bounded and predictable under changes of the grid.
\end{itemize}
The eight axes of panel (b) are defined as follows.
\begin{itemize}
\item \emph{Parameter axes} \(f_B,\ldots,k_{DW}\): median of \(\bar\varepsilon_j\) over the full \((\beta,n_{\mathrm{seg}})\) grid of Figures~\ref{fig:inverseHeatmap} and~\ref{fig:inverseTradeoff}, i.e., the typical recovery of each parameter over the forcing protocols and temporal resolutions.
\item \emph{Inverse speed}: median of the training time over the full \((\beta,n_{\mathrm{seg}})\) grid.
\item \emph{Grid robustness}: standard deviation of \(E_{\mathrm{mean}}\) over the full \((\beta,n_{\mathrm{seg}})\) grid of Figures~\ref{fig:inverseHeatmap} and~\ref{fig:inverseTradeoff}. A small spread indicates a reconstruction quality that is insensitive to the forcing protocol and the temporal resolution.
\end{itemize}

Panel (a) thus assesses the discrete map itself: its endpoint and frequency--temporal accuracy over common temporal grids, its cost, and its predictability under grid changes. Panel (b) assesses the same integrators as components of BM-INR, in terms of parameter-wise recovery, training cost, and sensitivity to the temporal grid. A solver suited to BM-INR should not collapse toward the center on any axis of either panel.

Explicit Euler is near the minimum on every forward axis and is therefore excluded from the inverse study. Although RK4 reaches high asymptotic endpoint accuracy once \(h\) is sufficiently small, it remains unstable throughout the common \(n_{\mathrm{seg}}=50,100,150\) grids. It consequently receives the minimum endpoint and frequency--temporal scores and remains poor in grid efficiency and stability, making it equally impractical inside the INR loop. The matrix exponential is intermediate in panel (a), but in panel (b), it receives the minimum score on four of the six parameter axes and is the slowest and least robust method, reflecting the failures discussed in Section~\ref{sec:inverseDiscretization}. Implicit Euler is its mirror image: it is the fastest inverse solver, but its first-order bias gives it the lowest scores on \(f_B\) and \(k_{DW}\), with a median \(k_{DW}\) error of \(14.2\%\), and only moderate robustness. Implicit midpoint is intermediate on nearly every axis of both panels. Radau~IIA is the only method without a weak axis: it attains the maximal score on all five forward axes, on all six parameter axes, and on inverse grid robustness. Its only cost is a moderate inverse speed, about 5 minutes for a run under default configuration, which buys an accuracy that, unlike that of the cheaper schemes, is maintained across forcing protocols and temporal grids. Within this benchmark, Radau~IIA is therefore the best-balanced integrator for BM-INR, which supports its use as the default forward operator.

\subsection{Ablation of the spectral derivative penalties}
\label{sec:lossAblation}

The loss \eqref{eq:loss} adds to the fidelity term the penalties \(\mathcal{L}_1\) and \(\mathcal{L}_2\) on the first and second spectral differences \eqref{eq:Ldi}. To isolate their contribution, we ablate their presence for every \(\beta\in\{1,2,5,10,20\}\), keeping every other setting of the default configuration. The full loss with \(\lambda_1=\lambda_2=5\) is the corresponding run of Figure~\ref{fig:inverseHeatmap}. Table~\ref{tab:lossAblation} reports \(\bar\varepsilon_j\), \(E_{\mathrm{mean}}\), and \(E_{\max\text{-}\mathrm{avg}}\) from \eqref{eq:inverseMetrics}. Each configuration is trained once per pulse train, and the table summarizes the five runs by their median and standard deviation over \(\beta\).

\begin{table}[ht]
\centering
\caption{Ablation of the spectral derivative penalties in \eqref{eq:loss} for Radau~IIA with \(n_{\mathrm{seg}}=100\). Full: \(\lambda_1=\lambda_2=5\). No \(\mathcal{L}_i\): \(\lambda_i=0\) and the other weight \(5\). Fidelity only: \(\lambda_1=\lambda_2=0\). Per-parameter errors \(\bar\varepsilon_j\), \(E_{\mathrm{mean}}\), and \(E_{\max\text{-}\mathrm{avg}}\), all in \(\%\). Each entry is the median over the five pulse trains \(\beta\in\{1,2,5,10,20\}\), with the sample standard deviation over \(\beta\) in parentheses. Within each column, the smallest median is in bold and the second smallest is underlined.}
\label{tab:lossAblation}
\small
\setlength{\tabcolsep}{4.5pt}
\begin{tabular}{l@{\quad}cccccc@{\quad}cc}
\toprule
Loss & \(f_B\) & \(k_{BW}\) & \(f_C\) & \(k_{CW}\) & \(f_D\) & \(k_{DW}\) & \(E_{\mathrm{mean}}\) & \(E_{\max\text{-}\mathrm{avg}}\)\\
\midrule
Full                 & \textbf{1.33} & \underline{0.60} & \underline{1.40} & \textbf{0.92} & \textbf{0.17} & \underline{0.35} & \textbf{0.88} & \textbf{1.80}\\
                     & {\scriptsize(\(\pm\)0.44)} & {\scriptsize(\(\pm\)0.28)} & {\scriptsize(\(\pm\)0.41)} & {\scriptsize(\(\pm\)0.44)} & {\scriptsize(\(\pm\)0.10)} & {\scriptsize(\(\pm\)1.53)} & {\scriptsize(\(\pm\)0.33)} & {\scriptsize(\(\pm\)0.99)}\\[2pt]
No \(\mathcal{L}_1\) & \underline{1.37} & \textbf{0.45} & 1.98 & \underline{0.97} & 0.22 & 0.39 & \underline{0.91} & \underline{2.21}\\
                     & {\scriptsize(\(\pm\)0.84)} & {\scriptsize(\(\pm\)0.28)} & {\scriptsize(\(\pm\)0.42)} & {\scriptsize(\(\pm\)0.34)} & {\scriptsize(\(\pm\)0.22)} & {\scriptsize(\(\pm\)3.76)} & {\scriptsize(\(\pm\)0.73)} & {\scriptsize(\(\pm\)3.09)}\\[2pt]
No \(\mathcal{L}_2\) & 2.69 & 3.41 & \textbf{1.36} & 1.20 & \underline{0.19} & \textbf{0.33} & 1.59 & 3.41\\
                     & {\scriptsize(\(\pm\)0.38)} & {\scriptsize(\(\pm\)0.47)} & {\scriptsize(\(\pm\)0.32)} & {\scriptsize(\(\pm\)0.22)} & {\scriptsize(\(\pm\)0.06)} & {\scriptsize(\(\pm\)0.06)} & {\scriptsize(\(\pm\)0.17)} & {\scriptsize(\(\pm\)0.44)}\\[2pt]
Fidelity only        & 9.91 & 7.73 & 2.02 & 2.23 & 0.26 & 1.32 & 3.92 & 9.91\\
                     & {\scriptsize(\(\pm\)2.65)} & {\scriptsize(\(\pm\)2.66)} & {\scriptsize(\(\pm\)0.30)} & {\scriptsize(\(\pm\)0.09)} & {\scriptsize(\(\pm\)0.04)} & {\scriptsize(\(\pm\)0.63)} & {\scriptsize(\(\pm\)0.95)} & {\scriptsize(\(\pm\)2.65)}\\[2pt]
\bottomrule
\end{tabular}
\end{table}

The fidelity term alone is not sufficient: without both penalties, the median aggregate errors are four to six times those of the full loss, and the degradation is concentrated in pool \(B\). This pool is small and has a long \(T_2\), so its shallow, narrow feature at \(3.5\)~ppm contributes little to an \(\ell_1\) misfit over all \(K=121\) offsets, whereas the difference penalties weight the local shape of the spectrum and restore the sensitivity to this feature. The two penalties play different roles. The second-difference term \(\mathcal{L}_2\) is the main contributor to resolving pool \(B\), while \(\mathcal{L}_1\) hardly changes the medians but reduces the spread across pulse trains. The full loss attains the smallest median of both aggregate errors, although not of every individual parameter, so the weights \(\lambda_1=\lambda_2=5\) are a compromise rather than tuned per parameter. Together with Section~\ref{sec:inverseDiscretization}, the ablation separates two ingredients of the inverse problem: the integrator decides whether the discrete forward map is accurate enough for identification, whereas the loss decides to which spectral features the fit is sensitive.

\section{Conclusion}\label{sec:conclusion}
We have studied the recovery of pool fractions and exchange rates from CEST Z-spectra as a parameter-identification problem for the Bloch-McConnell system under shaped pulse trains, a setting in which the parameter-to-data map is available only via a time integrator. BM-INR represents the parameter field by a coordinate-based network, and the training loop is driven by fitting the Z-spectra via a differentiable numerical solver. Composing the affine one-step maps into a pulse propagator makes the training cost depend on the temporal resolution of a single pulse but hardly on the number of pulses.

In our theoretical analysis, we derive that the forced BM system is non-expansive in a diagonally-weighted Euclidean norm. This analysis connects the global forward error to local defects through the method's stability. This theory supports empirical results showing improved performance with B-stable methods such as implicit Euler or Radau~IIA, whereas explicit Euler and RK4 often require excessively small step sizes to achieve sufficient accuracy.

The numerical experiments show that forward and inverse accuracy are related but not interchangeable. A tolerance on the forward error alone is not a reliable criterion for the inverse problem, since temporal grids that are accurate for the ODE can still be too coarse for parameter identification, and integrators with the same forward accuracy can yield very different reconstructions. Among the tested schemes, Radau~IIA combines the highest forward accuracy with the most robust parameter recovery: its reconstructions remain accurate across pulse-train lengths and temporal resolutions, so that a single temporal resolution serves all tested protocols, and for a given training budget, it is more accurate than the cheaper first-order scheme on a finer grid.

The framework is not tied to the four-pool model of the experiments. The forward operator, the INR parameterization, and the weighted non-expansiveness argument can be formulated for an arbitrary number of pools, so BM-INR generalizes to other pool configurations. Moreover, higher-order solvers satisfying the favorable properties of schemes like Radau~IIA could also be considered in this framework. Several directions remain open. In the present study, the relaxation parameters can be estimated jointly with the exchange parameters. Tests on real scans can assess the robustness of the reconstruction to measurement noise and to \(B_0\) and \(B_1\) inhomogeneities. Finally, since the discretization error of Radau~IIA is no longer the limiting factor, further gains are expected from the design of the network, the optimization process, and the regularization terms.

\section*{Acknowledgements}
Chu Chen acknowledges support from City University of Hong Kong for the current post at the University of Cambridge. C.B.S. acknowledges support from the Royal Society Wolfson Fellowship, the EPSRC Advanced Career Fellowship EP/V029428/1, and the Wellcome Innovator Awards 215733/Z/19/Z and 221633/Z/20/Z. D.M. and C.B.S. acknowledge support from the EPSRC programme grants EP/V026259/1 and EP/Y028783/1 and from the European Union through the Marie Sk\l{}odowska-Curie Actions Staff Exchanges project REMODEL (grant agreement 101131557).

\clearpage
\bibliographystyle{unsrt}
\bibliography{references}

\appendix

\section{Proof of Lemma~\ref{lemma:BMdiagonalScaling}}\label{app:additionalProofs}
\begin{proof}[Proof of Lemma~\ref{lemma:BMdiagonalScaling}]

Recalling that
\[
\mathbf D = \mathrm{BlockDiag}(\I_3,f_B^{-1}\I_3,f_C^{-1}\I_3,f_D^{-1}\I_3) = \mathbf{D}_0\otimes \I_3,
\]
where
\[
\mathbf{D}_0:=\mathrm{diag}(1,f_B^{-1},f_C^{-1},f_D^{-1}),
\]
we see that its condition number is
\[
\kappa_2(\mathbf D) = \frac{\max\{1,f_B^{-1},f_C^{-1},f_D^{-1}\}}{\min\{1,f_B^{-1},f_C^{-1},f_D^{-1}\}} = \frac{1/\min\{1,f_B,f_C,f_D\}}{1/\max\{1,f_B,f_C,f_D\}} = \frac{\max\{1,f_B,f_C,f_D\}}{\min\{1,f_B,f_C,f_D\}}.
\]
The other matrices of interest are
\begin{align*}
\mathbf{S}(t)&=\mathrm{BlockDiag}(\mathbf{S}_W(t),\mathbf{S}_B(t),\mathbf{S}_C(t),\mathbf{S}_D(t)),\\
\mathbf H&= \mathbf K \otimes \I_3 - \mathbf{R},\quad \mathbf{R}:=\mathrm{BlockDiag}(\mathbf R_W,\mathbf R_B,\mathbf R_C,\mathbf R_D),\\
\mathbf{A}(t)&=\mathbf{S}(t) + \mathbf H.
\end{align*}
Since $\mathbf S(t)$ is block diagonal with skew-symmetric blocks, and each corresponding block of $\mathbf D$ is a scalar multiple of $\I_3$, we have
\[
    \mathbf S(t)^\top\mathbf D
    +\mathbf D\mathbf S(t)=0.
\]
This implies that $\mathbf{A}(t)^\top \mathbf D + \mathbf D \mathbf{A}(t) = \mathbf H^\top \mathbf D + \mathbf D \mathbf H$ for every $t\geq 0$. First of all, it is immediate to see that
\[
\mathbf{R} \succeq \alpha\I_{12},\quad \alpha:=\left(\min_{X\in\{W,B,C,D\}}\min\{R^X_1,R^X_2\}\right).
\]
Moreover, given the compatible Kronecker product structures of both $\mathbf K$ and $\mathbf D$, it suffices to study the $4\times 4$ matrix
\[
\begin{split}
\mathbf{D}_0\mathbf K &= \begin{bmatrix} 
-(k_{WB}+k_{WC}+k_{WD}) & k_{BW} & k_{CW} & k_{DW} \\
k_{WB}/f_B & -k_{BW}/f_B & 0 & 0 \\
k_{WC}/f_C & 0 & -k_{CW}/f_C & 0 \\
k_{WD}/f_D & 0 & 0 & -k_{DW}/f_D
\end{bmatrix} \\
&=\begin{bmatrix} 
-\sum_{X\in\{B,C,D\}} f_Xk_{XW} & k_{BW} & k_{CW} & k_{DW} \\
k_{BW} & -k_{BW}/f_B & 0 & 0 \\
k_{CW} & 0 & -k_{CW}/f_C & 0 \\
k_{DW} & 0 & 0 & -k_{DW}/f_D
\end{bmatrix},
\end{split}
\]
where the second equality comes from the balance laws $k_{XW}f_X=k_{WX}$, $X\in\{B,C,D\}$. Thus
\[
\mathbf{D}_0\mathbf K = -\sum_{X\in\{B,C,D\}}\frac{k_{XW}}{f_X}(e_X-f_Xe_W)(e_X-f_Xe_W)^\top,
\]
where $e_X\in\mathbb{R}^4$, $X\in\{W,B,C,D\}$ are the vectors of the canonical basis. Since $k_{XW}/f_X\ge 0$, this matrix is symmetric negative semi-definite, and so is its Kronecker product with $\I_3$. Therefore, we can see that
\[
\mathbf H^\top \mathbf{D} + \mathbf{D}\mathbf H = -2\mathbf{R}\mathbf{D} + 2\left(\mathbf{D}_0\mathbf K\right)\otimes \I_3\preceq -2\mathbf{R}\mathbf{D} \preceq -2 \alpha \mathbf{D}.
\]
It now remains to show that $\mu_2(\mathbf{D}^{1/2}\mathbf{A}(t)\mathbf{D}^{-1/2})\leq -\alpha$. This follows from the definition of the logarithmic norm:
\begin{align*}
\mu_2(\mathbf{D}^{1/2}\mathbf{A}(t)\mathbf{D}^{-1/2}) &= \lambda_{\max}\left(\frac{\mathbf{D}^{1/2}\mathbf{A}(t)\mathbf{D}^{-1/2}+\mathbf{D}^{-1/2}\mathbf{A}(t)^\top\mathbf{D}^{1/2}}{2}\right) \\
&=\lambda_{\max}\left(\mathbf{D}^{-1/2}\left(\frac{\mathbf D \mathbf{A}(t) + \mathbf{A}(t)^\top \mathbf{D}}{2}\right)\mathbf{D}^{-1/2}\right)\\
&\leq \lambda_{\max}\left(-\alpha \mathbf{D}^{-1/2}\mathbf{D}\mathbf{D}^{-1/2}\right)\\
&=-\alpha.
\end{align*}
\end{proof}

\end{document}